\documentclass[10pt, onecolumn,superscriptaddress,aps,physrev,nofootinbib]{revtex4-2}
\usepackage{graphicx}
\usepackage{dcolumn}
\usepackage{bm}
\usepackage{booktabs}   
\usepackage{amssymb}
\usepackage{amsmath}
\usepackage[table]{xcolor}
\usepackage{xurl}
\usepackage[caption=false]{subfig}
\usepackage{placeins}
\usepackage{hyperref}
\makeatletter
\@ifundefined{frontmatter@title@format}{}{%
  \renewcommand*{\frontmatter@title@format}{\huge\bfseries\centering}%
}
\@ifundefined{frontmatter@authorformat}{}{%
  \g@addto@macro\frontmatter@authorformat{\large\bfseries}%
}
\renewcommand*{\frontmatter@abstractheading}{\vspace{12pt}\centerline{\textbf{ABSTRACT}}\medskip}
\makeatother

\begin{document}

\title{Fast and accessible day-ahead electricity price forecasting with next-generation reservoir computing}

\author{Roman Lind}
\affiliation{Ludwig-Maximilians-Universität München, Faculty of Physics, Geschwister-Scholl-Platz 1, 80539 Munich, Germany}

\author{Karoline Brucke}
\affiliation{DLR-Institute of Networked Energy Systems, Carl-von-Ossietzky-Str. 15, 26129 Oldenburg, Germany}

\author{Davide Prosperino}
\affiliation{Ludwig-Maximilians-Universität München, Faculty of Physics, Geschwister-Scholl-Platz 1, 80539 Munich, Germany}

\author{Sagar Pandit}
\affiliation{Europa-Universität Flensburg, Auf dem Campus 1, 24943 Flensburg, Germany}

\author{Christoph Räth}
\email[Corresponding author: ]{Christoph.Raeth@dlr.de}
\affiliation{Ludwig-Maximilians-Universität München, Faculty of Physics, Geschwister-Scholl-Platz 1, 80539 Munich, Germany}
\affiliation{Institut für Frontier Materials auf der Erde und im Weltraum, Deutsches Zentrum für Luft- und Raumfahrt (DLR), 51170 Cologne, Germany}
\affiliation{Entrox Systems, Munich, Germany}

\begin{abstract}
Accurately predicting day-ahead electricity prices is essential for short-term market operations, yet state-of-the-art deep learning models impose high computational, data, and expertise barriers that hinder widespread adoption. This paper presents the first application of next-generation reservoir computing (NG-RC) to day-ahead electricity price forecasting, establishing an accessible, fast, and industry-ready framework built exclusively on publicly available data. By combining deterministic time-delay feature embeddings with key exogenous drivers, including fuel and carbon prices, calendar encodings, load indicators, and renewable generation forecasts, NG-RC captures nonlinear market dynamics via closed-form ridge regression, eliminating gradient-based backpropagation, random weight initialization, and extensive hyperparameter tuning. Evaluated on hourly data from the German-Luxembourg (DE-LU) day-ahead market (2023--2025), our approach achieves a mean absolute error (MAE) of 16.75~EUR/MWh, matching the accuracy of sophisticated deep neural architectures with a fraction of the mathematical and software complexity. Furthermore, even a simplified linear parametrization of NG-RC achieves an MAE of 17.32~EUR/MWh, reducing forecasting error by 3.5\% while accelerating training by a factor of 120 (to 0.72\,s on single-node, general-purpose CPU hardware) compared to the state-of-the-art LEAR benchmark. This efficiency enables rapid retraining and deployment in real-time and edge energy management systems.
\end{abstract}

\maketitle

\section*{\label{sec:intro}Introduction}

Day-ahead electricity price forecasting (EPF) serves as a foundational component for short-term operational management, risk mitigation and algorithmic trading within modern liberalized power systems~\cite{weron2014electricity, benamor2025recurrent}. The accelerated transition toward decarbonized power grids has led to an unprecedented expansion of variable renewable energy (VRE) generation, primarily wind and solar photovoltaics~\cite{iea2024renewables}. While reducing carbon intensity, the intermittent nature of VRE generation introduces severe supply-side variability, amplifying short-term price volatility, the frequency of negative price events, and sudden price spikes~\cite{weron2014electricity, lago2021forecasting}. Concurrently, price dynamics in wholesale power markets remain tightly coupled to fluctuating primary fuel markets (such as natural gas, oil and coal) and carbon emission allowance prices under mechanisms like the European Union Emissions Trading System (EU ETS)~\cite{ziel2018lasso, benamor2024bridging}.

Modern energy systems are undergoing a fundamental structural transition: a historically centralized architecture dominated by a few large, controllable power plants is giving way to highly decentralized landscapes with active, distributed market participants. An increasing number of these end-users actively engage in trading or autonomously optimize their flexibility resources (e.g., battery storage, heat pumps, electric vehicles) against dynamic electricity prices~\cite{SOUSA2019367}. This behavioral shift is reinforced by regulatory mandates, such as European Union frameworks requiring electricity suppliers to offer dynamic tariffs to small consumers as of 2025 (e.g. EU Directive 2019/944 and EU 2024/1711).  

Consequently, accurate day-ahead price forecasting is no longer only vital for traditional utility functions, such as generation asset optimization, cross-border interconnect trading, battery energy storage system scheduling, and aggregator-led demand-side management~\cite{weron2014electricity, lago2021forecasting}. It has also become relevant for consumer-level economics and overall grid operational stability. However, modeling day-ahead electricity prices presents distinct mathematical and econometric challenges. Power markets exhibit non-stationary behaviors, complex multi-scale seasonal periodicities (daily, weekly and annual), strong intra-day autoregressive dependencies, and steep non-linear responses to supply-demand imbalances driven by the system's underlying merit-order supply curve~\cite{weron2014electricity, ziel2018lasso}.

Technically speaking, the task of day-ahead EPF can be broken down into developing a surrogate model for EUPHEMIA, which is the official algorithm used in the European single day-ahead coupling to clear electricity markets simultaneously across more than 25 countries~\cite{euphemia2024public, madani2015computationally}. Every day at noon, it collects all buy and sell orders submitted to European power exchanges alongside the available cross-border transmission capacities provided by transmission system operators. By solving a mixed-integer linear programming optimization problem, the algorithm calculates market-clearing prices and traded volumes for each bidding zone for all 24 hours of the following day~\cite{madani2015computationally}. Its core objective is to maximize overall social welfare (the sum of consumer surplus, producer surplus, and congestion rent) while respecting physical network constraints and complex bidding conditions. Consequently, EUPHEMIA enables efficient cross-border power trading by automatically routing electricity from low-price regions to high-price regions up to the limit of interconnector capacities.

Historically, methodologies developed for EPF have diverged into two main modeling paradigms: econometric statistical frameworks and artificial intelligence/machine learning techniques~\cite{weron2014electricity}. Econometric approaches, including high-dimensional autoregressive models, vector autoregressions, and regularized linear regressions like LASSO and Elastic Net, offer computational efficiency, mathematical tractability, and direct parameter interpretability~\cite{ziel2018lasso, weron2014electricity}. Despite these advantages, purely linear models are inherently limited in capturing localized non-linearities, threshold effects and complex interactions among fundamental market drivers, particularly along the steep segments of the merit-order curve during high-volatility regimes~\cite{ziel2018lasso, lago2021forecasting}.

Conversely, non-linear machine learning frameworks, particularly deep learning architectures such as long short-term memory (LSTM) networks, gated recurrent units, and multi-branch hybrid models combining linear experts with deep neural networks~\cite{benamor2025recurrent, benamor2024bridging}, excel at learning complex functional mappings and temporal dependencies across high-dimensional feature spaces~\cite{lago2021forecasting}. However, these deep learning paradigms carry substantial operational drawbacks. Standard recurrent networks trained via gradient-based algorithms (e.g., backpropagation through time (BPTT)) incur substantial computational overhead, extensive training durations and tedious hyperparameter optimization across network depth, learning rates, and regularization layers~\cite{lago2021forecasting, gauthier2021next}. In operational day-ahead environments, where price models must undergo frequent retraining to incorporate newly published load forecasts, weather updates, and fuel spot prices, these computational demands present significant implementation barriers~\cite{lago2021forecasting}.  

To bridge predictive performance with practical industrial readiness, we propose a pragmatic, domain-oriented taxonomy anchored in the computational trade-offs analyzed by Lago et al.~\cite{lago2021forecasting}. Specifically, we heuristically categorize EPF models into heavy-weight and light-weight algorithms according to their hardware footprint, hyperparameter search complexity, and execution speed. To mitigate the computational burdens of heavy-weight architectures, algorithmic approaches like the LASSO Estimated AutoRegressive model (LEAR)~\cite{lago2021forecasting} or XGBoost~\cite{BIRO2026101583, chen2016xgboost}, as a state-of-the-art algorithm, have been successfully applied to the task of EPF. Furthermore, applying unconventional computing frameworks such as reservoir computing (RC) constitutes a novel, largely unexplored direction in the electricity domain~\cite{brucke2024}. This paper focuses on integrating and evaluating RC for EPF, thereby broadening the scope of the light-weight modeling toolbox.

In classical RC (often implemented via echo state networks (ESN)), input time series act as external drivers for a fixed, randomly generated, high-dimensional recurrent network known as the reservoir. Since internal hidden weights remain untuned, training is restricted entirely to the linear output readout layer via regularized linear least-squares regression, drastically accelerating training speed~\cite{jaeger2001echo, lukosevicius2009}. Since the feature structure is deterministic, finding the optimal predictive weights does not require complex iterative training or deep learning backpropagation. Instead, the final output model is computed directly in a single analytical step using regularized linear regression, which balances model accuracy with stability to prevent overfitting~\cite{NSCE05500}. Nevertheless, classical RC is sensitive to a range of reservoir hyperparameters such as reservoir size, spectral radius and network connectivity as well as to random weight initializations.

NG-RC addresses these limitations by replacing randomized recurrent networks with a fully deterministic feature transformation based on time-delayed inputs~\cite{gauthier2021next}. Instead of relying on random connections, NG-RC builds a combined feature profile made up of three parts: a constant baseline offset, a set of linear observations tracking historical time delays across market variables (such as energy prices, demand forecasts, renewable output, and fuel inputs), and, where beneficial, a set of non-linear interactions created by combining those variables (for instance, multiplying load demand by natural gas prices). As a result, when paired with domain-informed physical and cyclical observables, NG-RC delivers predictive power comparable to deep neural networks while keeping the ultra-fast execution speeds, guaranteed reproducibility, and simplicity of standard linear regression~\cite{gauthier2021next, NSCE05500}.

While NG-RC was originally demonstrated on synthetic chaotic dynamical systems (such as the Lorenz attractor~\cite{lorenz1963deterministic}), Brucke et al.~\cite{brucke2024} recently provided one of its first empirical applications in the energy domain by benchmarking NG-RC against classical ESNs and deep LSTMs for 24-hour day-ahead residential energy demand forecasting. Brucke et al.~\cite{brucke2024} established that NG-RC achieved superior prediction accuracy in terms of root mean squared error, effectively captured erratic consumption volatility, and offered streamlined hyperparameter tuning. However, their investigation was strictly confined to univariate residential load profiles and noted performance challenges under zero-demand edge cases. Prior to the present study (to the best of our knowledge), NG-RC had not been extended to multivariate wholesale electricity price forecasting, which involves complex multi-driver market dynamics and merit-order supply dynamics.

From an operational perspective, incorporating deterministic NG-RC algorithms into day-ahead energy trading and asset scheduling presents a compelling business case. By providing state-of-the-art predictive performance at a fraction of the computational and financial cost of deep neural networks, NG-RC enables energy market participants to conduct efficient forecasting operations on standard computing hardware. Furthermore, the underlying simplicity of NG-RC drastically lowers mathematical and software-side barriers to entry, allowing teams to implement advanced forecasting algorithms without specialized deep learning expertise.

In this study, we address a 24-hour day-ahead forecasting horizon evaluated at an hourly data granularity, yielding a prediction vector of 24 discrete time steps per forecast day.

The principal contributions of this work are summarized as follows:
\begin{enumerate}
    \item \textbf{First application of next-generation reservoir computing to electricity price forecasting:} We introduce a multivariate NG-RC framework tailored for day-ahead electricity price forecasting, integrating autoregressive price lags, calendar periodicities, fundamental power system forecasts, and exogenous commodity spot prices.
    \item \textbf{Comprehensive benchmarking against state-of-the-art baselines:} We evaluate the predictive performance and computational efficiency of NG-RC against leading baseline models and conduct an indirect comparison against high-capacity, heavy-weight models such as the recurrent architectures proposed by Ben Amor and Ziel~\cite{benamor2025recurrent}.
    \item \textbf{Practical assessment of operational efficiency:} Building upon the taxonomy of Lago et al.~\cite{lago2021forecasting}, which categorizes electricity price forecasting methods into heavy-weight (e.g. deep neural networks) and light-weight classes, we position NG-RC as an efficient addition to the light-weight EPF toolkit. We demonstrate its industrial readiness by showcasing rapid training execution and hyperparameter optimization feasible on standard personal hardware.
\end{enumerate}

\subsection*{State of Research}\label{sec:literature}

Electricity price forecasting has developed over the past two decades into a mature discipline at the intersection of energy economics, operational research, and machine learning~\cite{weron2014electricity}. The progressive deregulation of wholesale electricity markets across Europe and North America introduced complex market-clearing mechanisms where continuous balance between supply and demand must be maintained under stringent physical grid constraints. Early literature in the field was dominated by linear statistical and econometric models, such as autoregressive, vector autoregressive (VAR), autoregressive integrated moving average models with exogenous inputs (ARIMAX) and generalized autoregressive conditional heteroskedasticity (GARCH) models. While these parametric models provided interpretability and low computational complexity, they struggled to capture the non-linear dynamics, intraday seasonality, and abrupt price spikes characteristic of wholesale electricity spot markets~\cite{weron2014electricity}.

The structural expansion of intermittent renewable energy sources (RES), predominantly wind energy and solar photovoltaics, fundamentally transformed price formation mechanisms across major European energy exchanges~\cite{olivares2023}. The zero-marginal-cost merit-order effect introduced by RES generation increased overall volatility and significantly escalated the frequency of zero and negative electricity prices~\cite{weron2014electricity, lago2021forecasting}. In response, the forecasting community pivoted toward non-linear machine learning and deep learning architectures capable of processing high-dimensional exogenous inputs, including grid load forecasts, weather predictions, and fossil fuel commodity prices~\cite{lago2021forecasting, olivares2023}.

\subsection*{Benchmarking and Computational Constraints in EPF}

To address methodological heterogeneity and the historical lack of reproducible evaluation standards across the EPF literature, Lago et al.~\cite{lago2021forecasting} introduced an open-access benchmark framework (\texttt{epftoolbox}). Covering five diverse electricity markets, Nord Pool (Northern Europe), PJM (United States), EPEX-BE (Belgium), EPEX-FR (France) and EPEX-DE (Germany), they established best-practice guidelines for rigorous EPF research. These mandate daily recalibration protocols evaluated over multi-year rolling horizons across multiple electricity markets, utilizing curated training and test sets and standard metrics such as rMAE and statistical significance testing via Diebold-Mariano tests and the model confidence set procedure~\cite{weron2014electricity, lago2021forecasting}. Under this benchmark~\cite{lago2021forecasting}, a regularized linear model with exogenous inputs (Lasso Estimated AutoRegressive model (LEAR)), representing a light-weight algorithm, and a Deep Neural Network (DNN), representing the heavy-weight class, serve as reference baselines according to our own pragmatic algorithm taxonomy.

Subsequent advancements on this standard benchmark pushed point forecasting accuracy further using specialized deep learning architectures. Notably, Olivares et al.~\cite{olivares2023} proposed NBEATSx (Neural Basis Expansion Analysis with Exogenous Variables), extending deep backward and forward residual stacks to incorporate exogenous covariates. NBEATSx demonstrated state-of-the-art accuracy across standard benchmark markets, outperforming baseline DNNs and traditional statistical models.

However, deep neural architectures such as NBEATSx, LSTMs, and deep DNNs rely on computationally intensive BPTT and non-convex gradient descent optimization. Executing continuous daily recalibration over multi-year horizons demands substantial GPU resources or substantial computational time~\cite{lago2021forecasting, brucke2024}. Moreover, the post-2021 European energy crisis regime, which was characterized by unprecedented natural gas price shocks, structural shifts in power generation, and record negative price frequencies, introduced severe non-stationarity~\cite{bara2024}. Models trained on pre-crisis distributions struggle to adapt swiftly to such structural breaks without frequent hyperparameter retuning and resource-heavy retraining~\cite{brucke2024}. 

\subsection*{Reservoir Computing in Load and Energy Forecasting}

Reservoir computing (RC) emerged as an alternative Recurrent Neural Network (RNN) framework designed to bypass the computational burdens and hardware constraints of backpropagation through time~\cite{jaeger2001echo, lukosevicius2009}. Originally formalized via echo state networks by Jaeger~\cite{jaeger2001echo} and Liquid State Machines by Maass et al.~\cite{maass2002real}, classical RC projects input signals into a high-dimensional state space governed by a sparsely connected recurrent network (the reservoir). Crucially, internal weight matrices of the high-dimensional embedding and reservoir remain untrained after random initialization under a constrained spectral radius. Training is strictly restricted to the linear readout matrix, which is solved via closed-form ridge regression (Tikhonov regularization). This reduces optimization to a single matrix inversion step, avoiding vanishing and exploding gradient phenomena.

In energy domain applications, classical RC and ESN architectures have seen success in short-term load forecasting and building energy management. Deihimi and Showkati~\cite{deihimi2012} applied standalone ESNs to STLF for 1-hour and 24-hour lead times, demonstrating that ESNs effectively capture non-linear load dynamics under variable temperature conditions. Bianchi et al.~\cite{bianchi2015} combined ESNs with principal component analysis to forecast electric loads across distribution networks, proving that spatial dimensionality reduction paired with reservoir dynamics yields highly accurate predictions. Ribeiro et al.~\cite{ribeiro2020} optimized ESN hyperparameters using Bayesian optimization algorithms to streamline the tuning of spectral radii and leaking rates. Furthermore, Guerra et al.~\cite{guerra2023} extended ESNs to probabilistic load forecasting, showing that deterministic quantile regression applied directly to reservoir states outperforms complex Bayesian MCMC sampling in computational speed while maintaining reliable uncertainty bounds.

Despite these strengths, classical ESNs remain sensitive to random matrix initialization, seed variance and complex hyperparameter tuning~\cite{Haluszczynski_2019}. To eliminate stochastic initialization entirely, Gauthier et al.~\cite{gauthier2021next} introduced next-generation reservoir computing, which establishes an explicit equivalence to non-linear vector autoregression (NVAR).

The first application of NG-RC to energy time-series forecasting was conducted by Brucke et al.~\cite{brucke2024}, who benchmarked NG-RC against LSTMs and classical ESNs for residential heat and electricity demand forecasting across building energy management system datasets. They demonstrated that NG-RC achieved superior predictive accuracy while offering orders-of-magnitude faster training and hyperparameter optimization, proving particularly effective at replicating volatile, erratic high-frequency dynamics. However, the study by Brucke et al. was strictly confined to energy demand and load profiles, leaving the application of NG-RC to wholesale electricity spot prices unaddressed.

\subsection*{Reservoir Computing in Electricity Price Forecasting}

While reservoir computing has established a presence in load forecasting, its explicit application to day-ahead electricity price forecasting remains sparse and fragmented. Direct prior literature utilizing ESNs or related reservoir models for EPF consists primarily of four studies:

\begin{enumerate}
    \item Crisostomi et al.~\cite{crisostomi2015} conducted one of the earliest dedicated studies applying ESNs to single-day-ahead hourly price forecasting using three years of historical data from the Italian electricity market (IPEX/GME). Utilizing a daily dynamic re-adaptation scheme where readout weights were continuously reestimated, their model significantly outperformed naive, empirical seasonal, and linear Kalman filtering benchmarks. However, their model operated purely autoregressively on past price lags without incorporating fundamental exogenous drivers such as wind power, solar generation, or commodity prices—a major limitation in modern unbundled power systems where weather-driven supply shifts dictate price formation.
    \item Chatzidimitriou et al.~\cite{chatzidimitriou2012} integrated evolved ESN models within the CASSANDRA multi-agent simulation platform to model bidding behavior and market settlement prices in the Greek day-ahead market. Autonomous software agents leveraged ESNs as internal learning mechanisms to adapt bidding strategies. Because the objective was agent-based market simulation, the forecaster was neither configured nor evaluated as a standardized standalone EPF model, nor was it benchmarked against rigorous statistical baselines.
    \item Bâra and Oprea~\cite{bara2024} examined EPF across Romanian and CEE day-ahead markets during the 2019–2022 energy crisis. They benchmarked deep learning models (LSTM, GRU, Bi-LSTM) against a standard ESN, with Bi-LSTM achieving superior point accuracy. However, their ESN relied on standard random matrix reservoirs rather than deterministic next-generation formulations and lacked systematic hyperparameter tuning tailored to reservoir dynamics.
    \item Klein et al.~\cite{klein2023} developed deep distributional time-series models for probabilistic forecasting of intraday electricity prices in the Australian National Electricity Market (NEM). While introducing sophisticated density frameworks for heavy-tailed distributions, their application targeted continuous high-frequency intraday trading rather than standardized day-ahead markets, and utilized deep neural density networks rather than deterministic or probabilistic NG-RC architectures.
\end{enumerate}

\subsection*{Research Gaps and Contributions}

We summarize the key research gaps at the intersection of reservoir computing and day-ahead electricity price forecasting, which this work systematically addresses by formulating a multivariate NG-RC framework incorporating grid load, renewable generation and fuel price drivers:

\begin{enumerate}
    \item \textbf{Performance Under Extreme Volatility Regimes:} Existing RC literature in EPF has not been tested against the unprecedented market volatility, structural shifts, and frequent negative prices seen in European spot markets (e.g., EPEX-DE) post-2021~\cite{bara2024}. We provide empirical validation of NG-RC performance specifically across this post-2021 structural regime.
    \item \textbf{Multivariate Exogenous Feature Space Integration:} Existing price-focused RC studies (e.g.~\cite{crisostomi2015}) rely strictly on univariate price lags. This paper formulates a rich multivariate NG-RC feature space explicitly incorporating exogenous renewable generation forecasts, grid load proxies, and commodity prices, while solely relying on publicly available data, thus lowering implementation barriers for possible industrial use cases~\cite{olivares2023, brucke2024}.
\end{enumerate}

Given the extensive volume of literature in electricity price forecasting, an exhaustive systematic review lies beyond the scope of this study; we refer the interested reader to recent comprehensive surveys~\cite{CHAI2024102132, en18123097, review23}. 

Nevertheless, two alternative emerging paradigms extending the state-of-the-art EPF toolbox warrant brief discussion. The first is quantum reservoir computing~\cite{od2026quantumreservoircomputingshortterm}, which integrates qubits into a reservoir architecture to exploit compact quantum states, superposition, and entanglement. However, these implementations rely on specialized quantum hardware, placing them beyond our focus on industry-ready, computationally efficient classical models. The second paradigm incorporates Large Language Models (LLMs) into EPF to capture event-driven news features as exogenous drivers~\cite{llmEPF26}. Despite their strong representation capabilities, LLM-enhanced architectures remain computationally intensive and expensive, excluding them from our operational scope.

In summary, this work presents, to the best of our knowledge, the first application and systematic evaluation of next-generation reservoir computing for day-ahead electricity price forecasting within the benchmark framework of Lago et al.~\cite{lago2021forecasting}.

\section*{\label{sec:results} Results and Discussion}

In this section, we present the empirical results of our dynamic optimization pipeline applied to the next-generation reservoir computing architecture for day-ahead electricity price forecasting. Following the rigorous evaluation practices established by Lago et al.~\cite{lago2021forecasting}, the dataset is partitioned chronologically: 
\begin{itemize}
    \item \textbf{Training Set (2023):} Used for parameter estimation.
    \item \textbf{Validation Set (2024):} Dedicated to dynamic feature selection and hyperparameter optimization.
    \item \textbf{Hold-Out Test Set (2025):} Strictly withheld during all development stages and utilized exclusively for out-of-sample performance evaluation.
\end{itemize}

\subsection*{Evaluation Metrics}

In accordance with EPF benchmark recommendations~\cite{lago2021forecasting}, Mean Absolute Percentage Error (MAPE) is excluded due to its severe instability and numeric distortion in zero or near-zero price regimes. To address this limitation while retaining relative error measurements, Symmetric Mean Absolute Percentage Error (sMAPE) is included. Furthermore, to enable comparative evaluation against neural network baselines such as Ben Amor and Ziel~\cite{benamor2025recurrent}, Directional Accuracy (DA) is incorporated, as predicting the sign of price shifts is critical for algorithmic trading strategies.

The evaluation metrics are defined as follows:

\begin{itemize}
    \item \textbf{Mean Absolute Error (MAE):}
    \begin{equation}
        \text{MAE} = \frac{1}{N} \sum_{t=1}^{N} |y_t - \hat{y}_t|
    \end{equation}

    \item \textbf{Root Mean Squared Error (RMSE):}
    \begin{equation}
        \text{RMSE} = \sqrt{\frac{1}{N} \sum_{t=1}^{N} (y_t - \hat{y}_t)^2}
    \end{equation}

    \item \textbf{Symmetric Mean Absolute Percentage Error (sMAPE):}
    \begin{equation}
        \text{sMAPE} = \frac{100\%}{N} \sum_{t=1}^{N} \frac{2 |y_t - \hat{y}_t|}{|y_t| + |\hat{y}_t| + \epsilon}
    \end{equation}
    where $\epsilon = 10^{-8}$ prevents division by zero.

    \item \textbf{Directional Accuracy (DA):}
    \begin{equation}
        \text{DA} = \frac{100\%}{N-1} \sum_{t=2}^{N} \mathbb{I}\left( \text{sgn}(y_t - y_{t-1}) = \text{sgn}(\hat{y}_t - y_{t-1}) \right)
    \end{equation}
    where $\mathbb{I}(\cdot)$ is the indicator function and $\text{sgn}(\cdot)$ denotes the sign function.

    \item \textbf{Relative Error Metrics (rMAE and rRMSE):} Measured relative to a weekly seasonal naive baseline $y_t^{\text{naive}} = p_{d-7, h}$~\cite{lago2021forecasting}:
    \begin{equation}
        \text{rMAE} = \frac{\text{MAE}}{\text{MAE}_{\text{naive}}}, \quad \text{rRMSE} = \frac{\text{RMSE}}{\text{RMSE}_{\text{naive}}}
    \end{equation}
\end{itemize}

\subsection*{Final Out-of-Sample Performance Evaluation}

For final testing, a consolidated model was trained on the combined 2023–2024 dataset using the selected optimal configuration and evaluated autoregressively across all 24-hour daily horizons of the unseen 2025 test set. To establish a comparison within the light-weight model class, we compare NG-RC against the LASSO Estimated AutoRegressive benchmark~\cite{lago2021forecasting}, XGBoost, and the 7-day Naive baseline. Furthermore, all models were evaluated under static settings (without any rolling recalibration) to isolate the baseline predictive power of NG-RC upon its introduction to electricity price forecasting. To emphasize simplicity, interpretability, and immediate industry readiness, we place the linear NG-RC formulation at the center of this analysis, while including the nonlinear (quadratic) and ensemble variants to illustrate the broader potential of the framework.

\begin{figure}[p]
  \centering
  \subfloat[NG-RC linear\label{fig:mae_evolution_ngrc_linear_linear}]{%
    \includegraphics[width=0.68\linewidth]{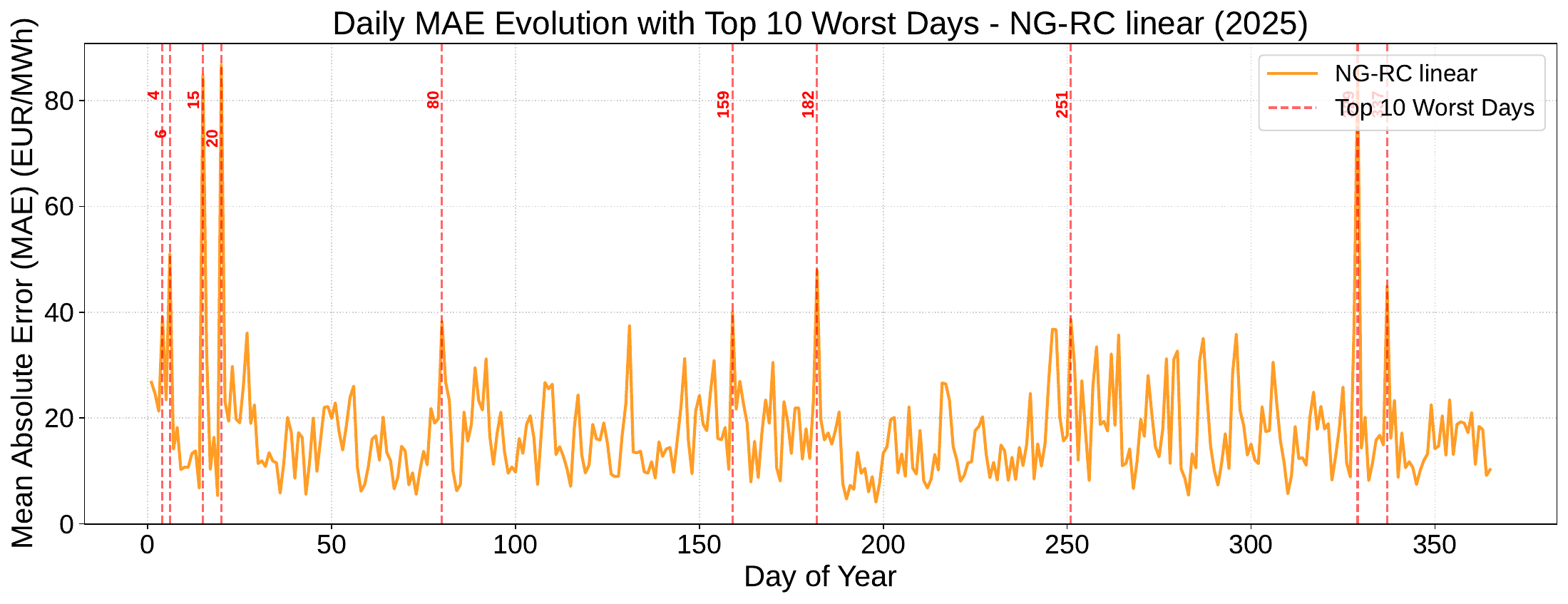}%
  }

  \vspace{0.25em}

  \subfloat[LEAR\label{fig:mae_evolution_lear}]{%
    \includegraphics[width=0.68\linewidth]{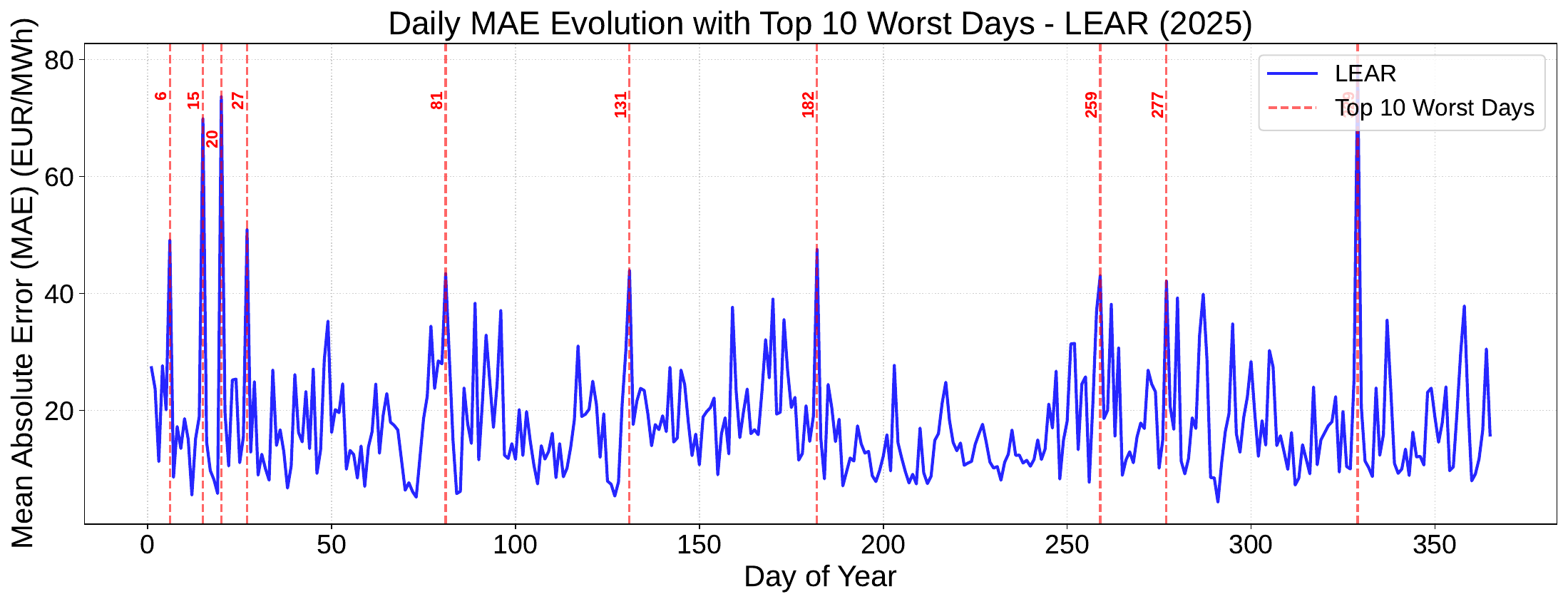}%
  }

  \vspace{0.25em}

  \subfloat[XGBoost\label{fig:mae_evolution_xgboost}]{%
    \includegraphics[width=0.68\linewidth]{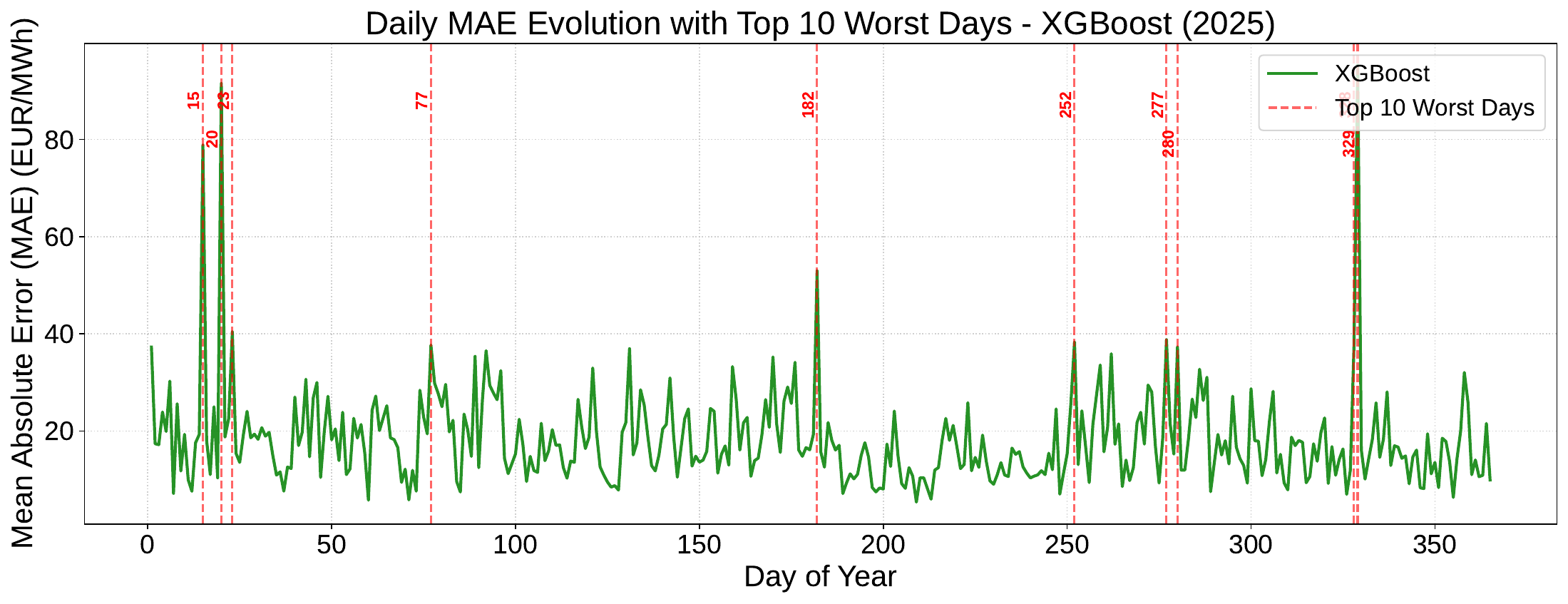}%
  }

  \vspace{0.25em}

  \subfloat[Naive 7-Day\label{fig:mae_evolution_persistence}]{%
    \includegraphics[width=0.68\linewidth]{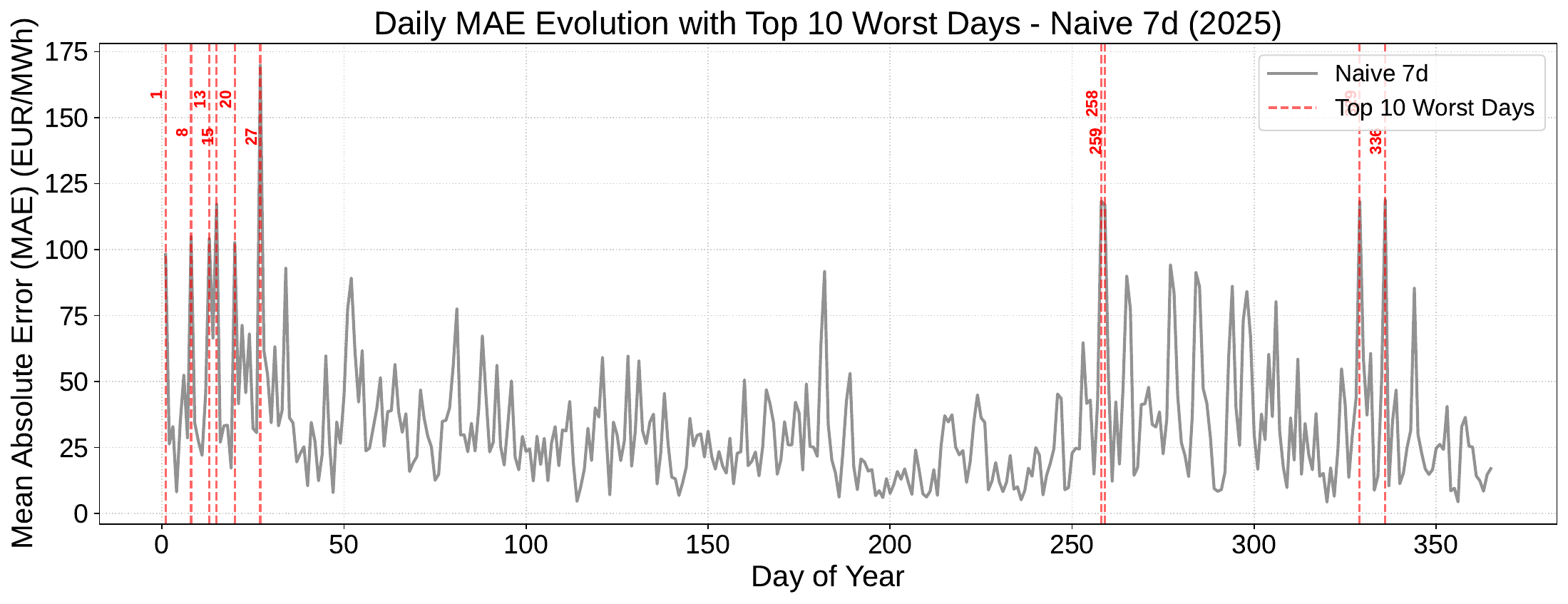}%
  }

  \caption{Daily MAE evolution across the 2025 out-of-sample test set for the evaluated forecasting models: (a) NG-RC linear, (b) LEAR, (c) XGBoost, and (d) Naive 7-Day persistence baseline.}
  \label{fig:mae_evolution_all}
\end{figure}

Table~\ref{tab:evaluation_metrics_final_all} summarizes performance across the full 2025 out-of-sample test period.

\begin{table}[htbp]
\centering
\caption{Final out-of-sample evaluation metrics on the 2025 test set.}
\label{tab:evaluation_metrics_final_all}
\resizebox{\columnwidth}{!}{
\begin{tabular}{l c c c c c c}
\toprule
Model & MAE (EUR/MWh) & RMSE (EUR/MWh) & rMAE & rRMSE & sMAPE (\%) & Directional Accuracy (\%) \\
\midrule
Naive 7D & 32.82 & 49.32 & 1.00 & 1.00 & 54.82 & 63.71 \\
XGBoost & 18.22 & 27.72 & 0.56 & 0.56 & 35.99 & 68.70 \\
LEAR & 17.94 & 27.33 & 0.55 & 0.55 & 35.70 & \textbf{69.22} \\
\textbf{NG-RC linear (ours)} & 17.32 & 26.96 & 0.53 & 0.55 & 35.36 & 68.93 \\
\textbf{NG-RC quadratic (ours)} & 18.70 & 29.51 & 0.57 & 0.60 & 36.31 & 67.39 \\
\textbf{NG-RC ensemble (ours)} & \textbf{16.75} & \textbf{26.65} & \textbf{0.51} & \textbf{0.54} & \textbf{34.69} & 68.99 \\
\bottomrule
\end{tabular}
}
\end{table}

The proposed \textbf{NG-RC linear} model achieves superior forecasting accuracy compared to all established light-weight benchmarks, outperforming both LEAR and XGBoost across MAE (17.32~EUR/MWh), RMSE (26.96~EUR/MWh), rMAE (0.53), and sMAPE (35.36\%). Notably, linear NG-RC performs on par with complex, heavy-weight neural architectures reported in recent literature, such as the LEM-KF-RNN proposed by Ben Amor and Ziel~\cite{benamor2025recurrent} (which reported an MAE of 17.625~EUR/MWh over a 15~January~2022 to 13~January~2025 test period), while maintaining significantly lower computational complexity and deterministic training.

The daily error evolutions for NG-RC linear, LEAR, XGBoost, and the Naive baseline are illustrated in Fig.~\ref{fig:mae_evolution_all}, with the ten highest-error outlier days highlighted.

Examining the standalone models in detail, \textbf{NG-RC linear} achieves the strongest performance across all error-magnitude metrics. Specifically, it records a mean absolute error of \textbf{17.32~EUR/MWh} ($\text{rMAE} = 0.53$), reducing absolute prediction errors by $47.2\%$ relative to the Naive 7D baseline ($32.82\text{ EUR/MWh}$), $4.9\%$ compared to XGBoost ($18.22\text{ EUR/MWh}$), and $3.5\%$ compared to LEAR ($17.94\text{ EUR/MWh}$). Furthermore, NG-RC linear attains a root mean squared error of \textbf{26.96~EUR/MWh} ($\text{rRMSE} = 0.55$), outperforming LEAR ($27.33\text{ EUR/MWh}$) and XGBoost ($27.72\text{ EUR/MWh}$). In relative percentage terms, it leads the individual benchmarks with a symmetric mean absolute percentage error (sMAPE) of \textbf{35.36\%}, improving upon LEAR ($35.70\%$), XGBoost ($35.99\%$), and Naive 7D ($54.82\%$). Finally, NG-RC linear achieves a directional accuracy of \textbf{68.93\%}, substantially surpassing the Naive 7D baseline ($63.71\%$) and outperforming XGBoost ($68.70\%$), while trailing LEAR ($69.22\%$) by only $0.29$ percentage points.

With respect to nonlinear extensions, the standalone \textbf{NG-RC quadratic} model yields slightly higher errors ($\text{MAE} = 18.70\text{ EUR/MWh}$, $\text{RMSE} = 29.51\text{ EUR/MWh}$), yet remains competitive with the established light-weight benchmarks. Notably, feature and hyperparameter optimization revealed distinct structural preferences between the two formulations: while linear NG-RC benefited from a longer history window to capture medium-term market dynamics, the quadratic variant selected a different feature subset and performed best over a shorter history window, capturing immediate nonlinear interactions without overfitting. Combining these complementary perspectives into an \textbf{NG-RC ensemble} achieves the strongest performance across every error-magnitude metric in Table~\ref{tab:evaluation_metrics_final_all}, reducing MAE to \textbf{16.75~EUR/MWh} ($\text{rMAE} = 0.51$), RMSE to \textbf{26.65~EUR/MWh} ($\text{rRMSE} = 0.54$), and sMAPE to \textbf{34.69\%}, alongside a directional accuracy of \textbf{68.99\%}. Pairing a short-term nonlinear NG-RC with a medium-term linear NG-RC thus represents a highly promising avenue for future work. However, a systematic investigation of nonlinear feature selection and multi-horizon NG-RC ensembles lies beyond the scope of this introductory paper and will be pursued in a dedicated follow-up study.

\subsection*{Granular Daily Performance}

\begin{figure}[htbp]
  \centering
  \subfloat[Best day NG-RC linear\label{fig:ngrc_linear_best}]{%
    \includegraphics[width=0.48\linewidth]{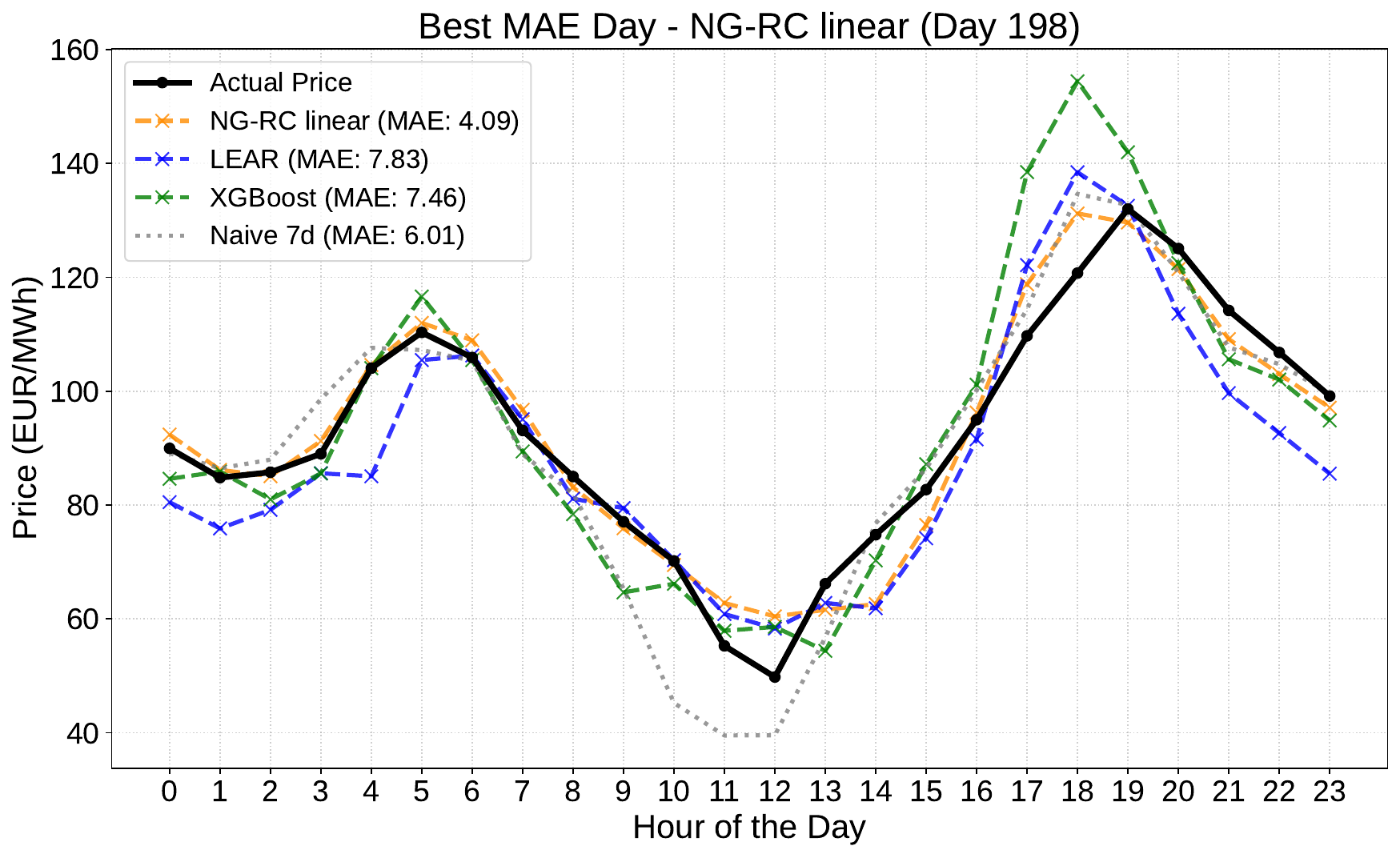}%
  }\hfill
  \subfloat[Best day NG-RC ensemble\label{fig:ngrc_ensemble_best}]{%
    \includegraphics[width=0.48\linewidth]{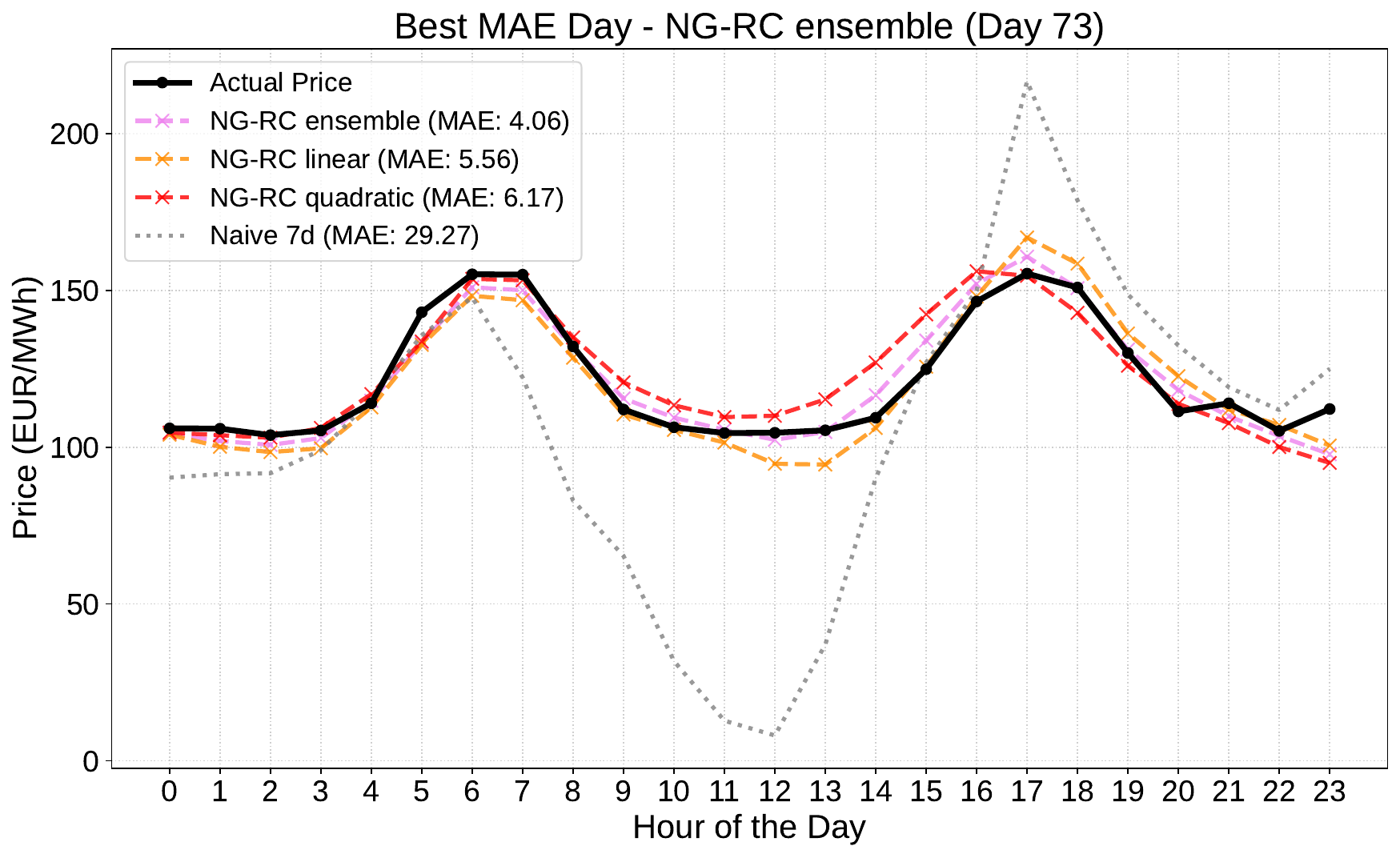}%
  }

  \vspace{0.8em}

  \subfloat[Median day NG-RC linear\label{fig:ngrc_linear_median}]{%
    \includegraphics[width=0.48\linewidth]{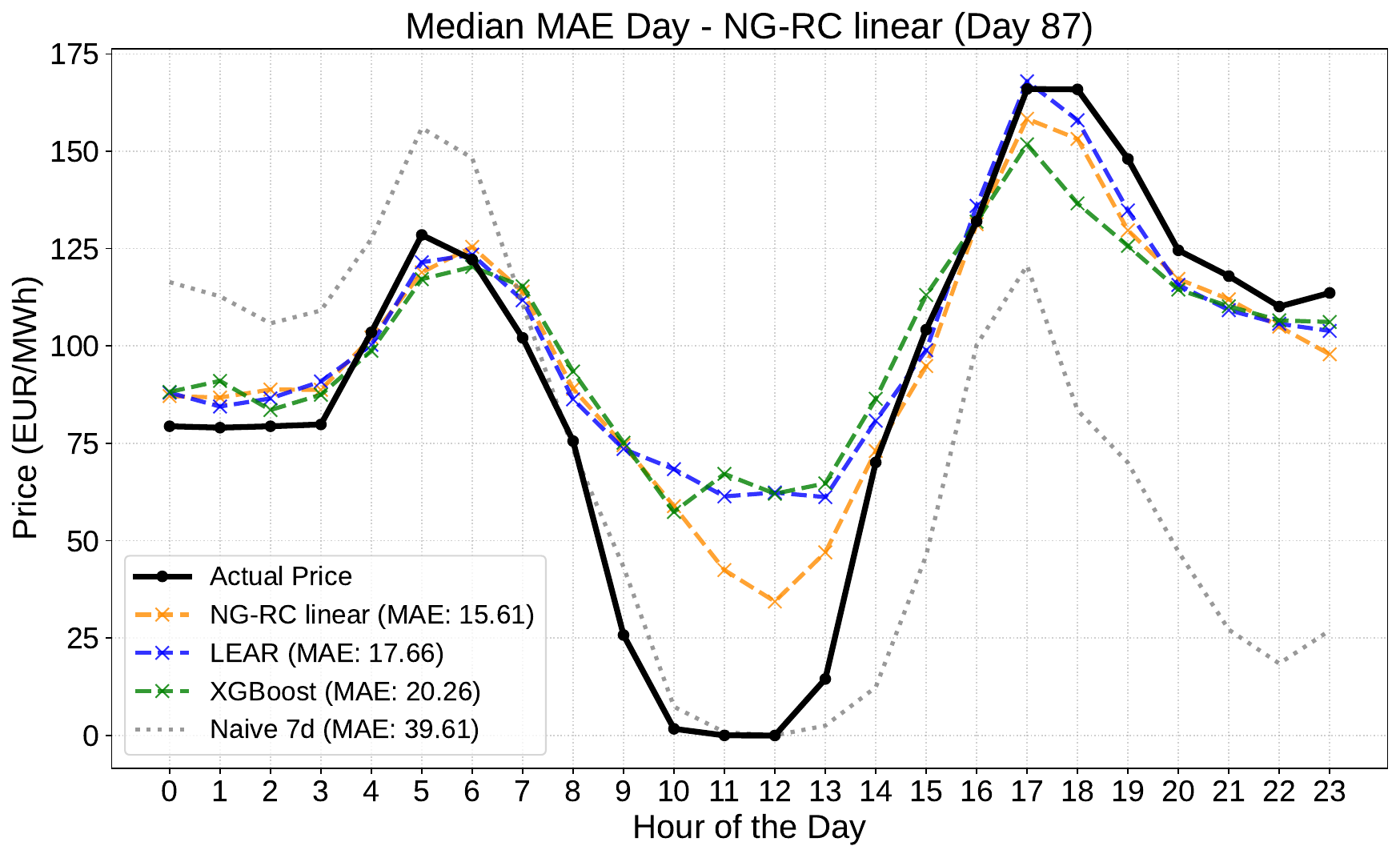}%
  }\hfill
  \subfloat[Median day NG-RC ensemble\label{fig:ngrc_ensemble_median}]{%
    \includegraphics[width=0.48\linewidth]{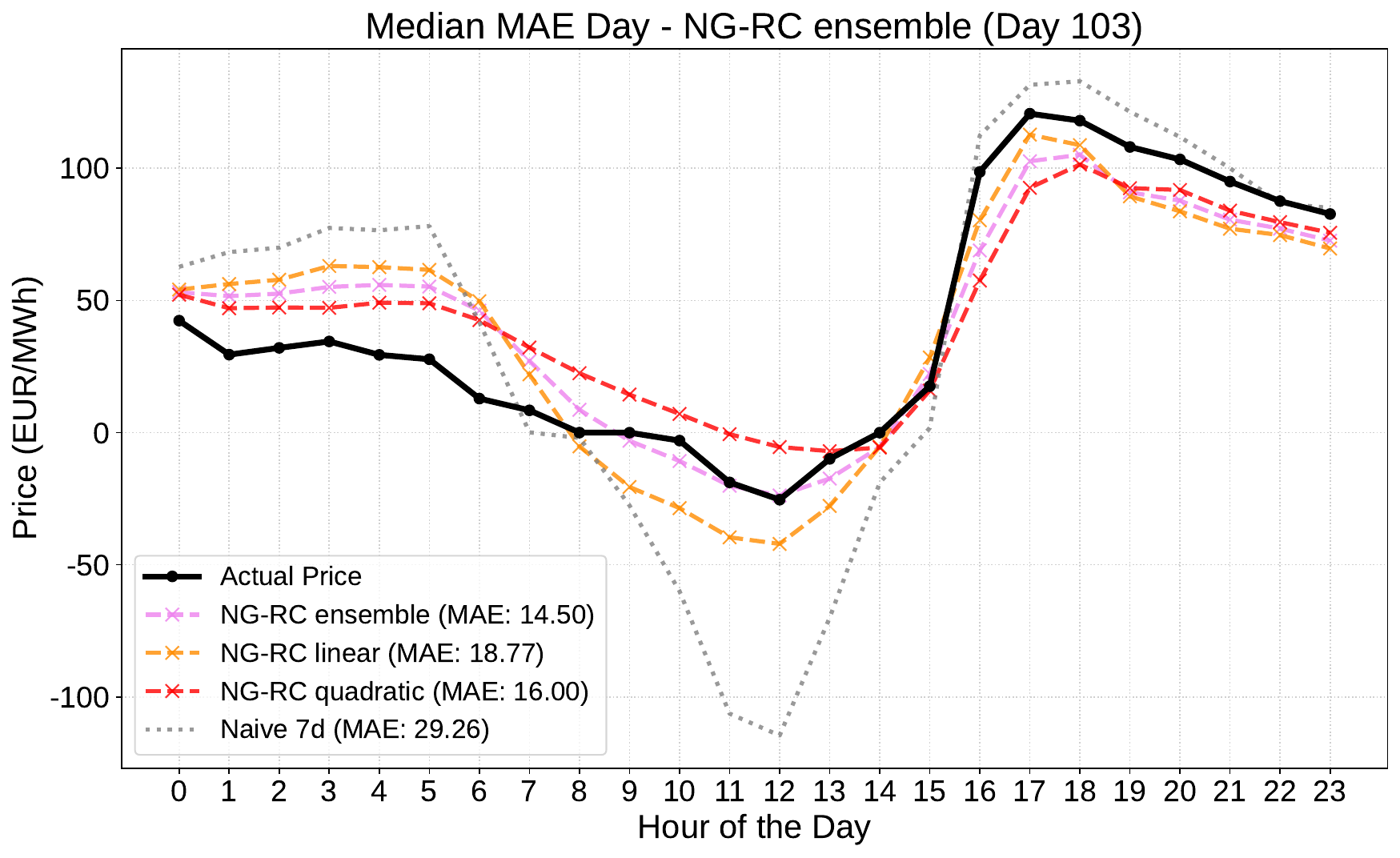}%
  }

  \vspace{0.8em}

  \subfloat[Mean day NG-RC linear\label{fig:ngrc_linear_mean}]{%
    \includegraphics[width=0.48\linewidth]{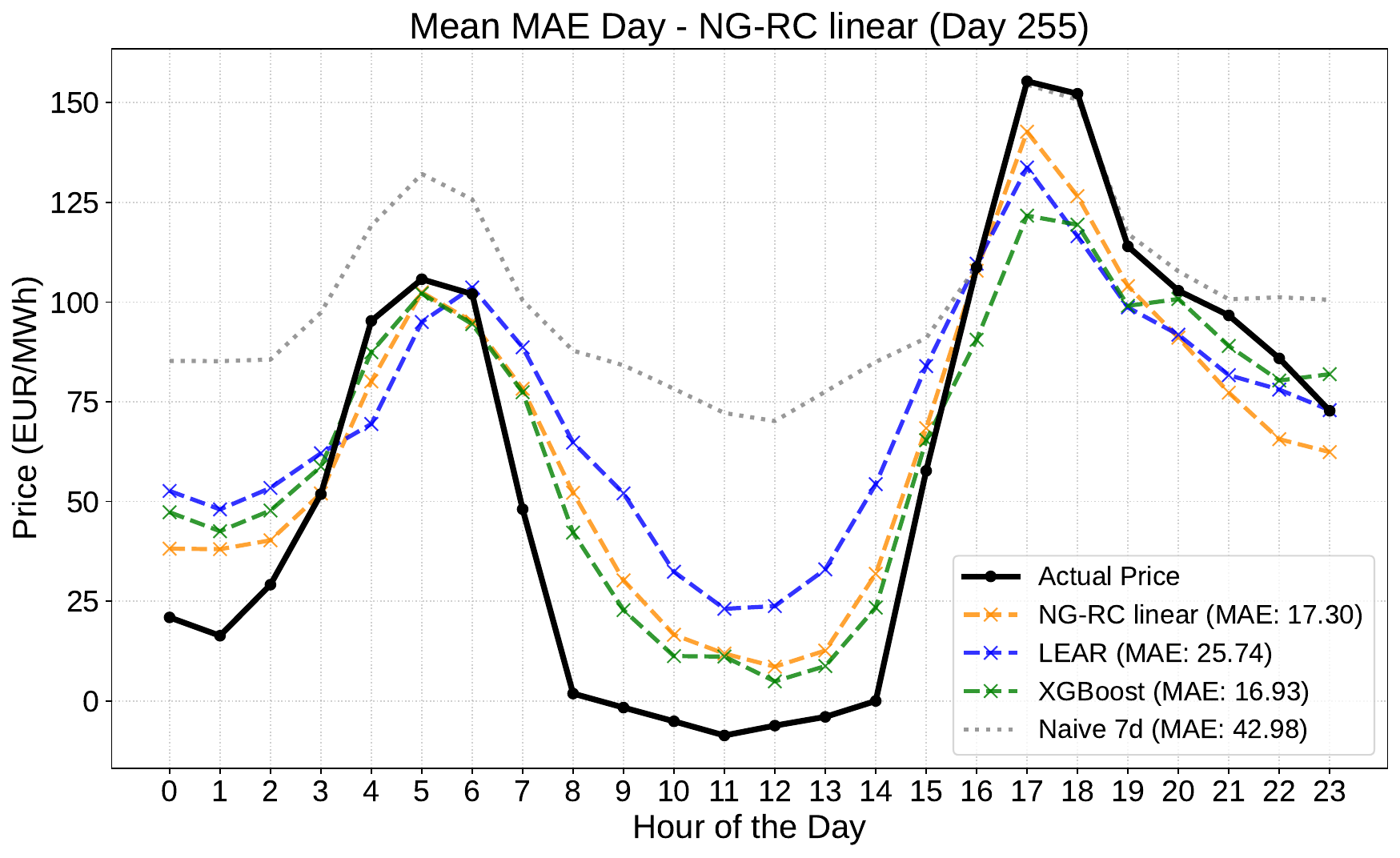}%
  }\hfill
  \subfloat[Mean day NG-RC ensemble\label{fig:ngrc_ensemble_mean}]{%
    \includegraphics[width=0.48\linewidth]{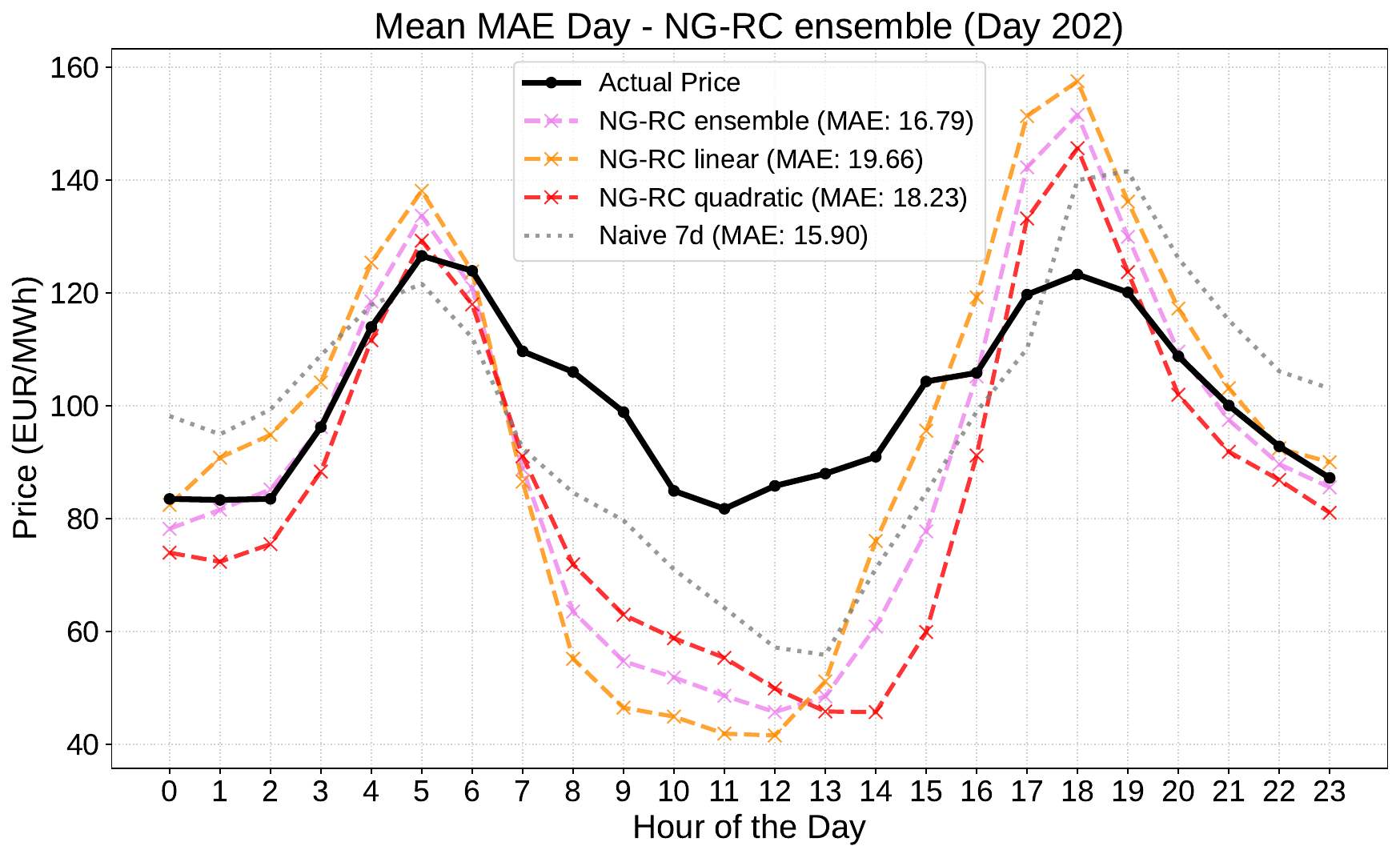}%
  }
  
  \caption{Out-of-sample 24-hour price trajectories on representative test days corresponding to the best, median, and mean daily MAE for NG-RC linear (a, c, e) alongside external benchmarks, and for NG-RC ensemble (b, d, f) alongside its individual linear and quadratic components.}
  \label{fig:ngrc_qualitative_examples}
\end{figure}

To illustrate model behavior across representative operating regimes, Fig.~\ref{fig:ngrc_qualitative_examples} examines individual test days corresponding to the best, median, and mean daily MAE for both NG-RC linear (left column, compared against external benchmarks) and NG-RC ensemble (right column, compared against its constituent linear and quadratic formulations).

\begin{description}
    \item[\textbf{(a) Best day -- NG-RC linear (Day 198)}] (Fig.~\ref{fig:ngrc_qualitative_examples}~(a)) All models capture the double-peaked daily price profile, characterized by morning and evening highs separated by a midday trough near $50\text{ EUR/MWh}$. NG-RC linear ($\text{MAE} = 4.09\text{ EUR/MWh}$) tracks the realized price trajectory most faithfully across all hours, whereas XGBoost ($\text{MAE} = 7.46\text{ EUR/MWh}$) and LEAR ($\text{MAE} = 7.83\text{ EUR/MWh}$) noticeably overshoot the evening peak.

    \item[\textbf{(b) Best day -- NG-RC ensemble (Day 73)}] (Fig.~\ref{fig:ngrc_qualitative_examples}~(b)) Electricity prices remain elevated throughout the day, oscillating between morning and evening peaks near $155\text{ EUR/MWh}$ and a shallow midday plateau around $105\text{ EUR/MWh}$. All three NG-RC formulations follow this trajectory closely, with the NG-RC ensemble ($\text{MAE} = 4.06\text{ EUR/MWh}$) improving upon both NG-RC linear ($\text{MAE} = 5.56\text{ EUR/MWh}$) and NG-RC quadratic ($\text{MAE} = 6.17\text{ EUR/MWh}$) by offsetting their minor morning and midday deviations. In contrast, the Naive 7D baseline ($\text{MAE} = 29.27\text{ EUR/MWh}$) severely mischaracterizes the regime, collapsing toward $0\text{ EUR/MWh}$ at midday and overshooting the evening peak above $210\text{ EUR/MWh}$.

    \item[\textbf{(c) Median day -- NG-RC linear (Day 87)}] (Fig.~\ref{fig:ngrc_qualitative_examples}~(c)) Prices drop to $0\text{ EUR/MWh}$ across the midday hours between a morning peak near $130\text{ EUR/MWh}$ and a steep evening surge reaching roughly $168\text{ EUR/MWh}$. NG-RC linear ($\text{MAE} = 15.61\text{ EUR/MWh}$) achieves the lowest error among all evaluated models. While every benchmark overestimates the zero-price midday trough (except the Naive 7D model), NG-RC linear captures the depth of the dip most closely and accurately reproduces both peaks compared to LEAR ($\text{MAE} = 17.66\text{ EUR/MWh}$), XGBoost ($\text{MAE} = 20.26\text{ EUR/MWh}$), and Naive 7D ($\text{MAE} = 39.61\text{ EUR/MWh}$).

    \item[\textbf{(d) Median day -- NG-RC ensemble (Day 103)}] (Fig.~\ref{fig:ngrc_qualitative_examples}~(d)) Prices decline steadily through the morning into negative territory, reaching roughly $-25\text{ EUR/MWh}$ at midday, before rebounding sharply to an evening peak near $115\text{ EUR/MWh}$. The NG-RC ensemble ($\text{MAE} = 14.50\text{ EUR/MWh}$) outperforms every individual baseline, including NG-RC quadratic ($\text{MAE} = 16.00\text{ EUR/MWh}$), NG-RC linear ($\text{MAE} = 18.77\text{ EUR/MWh}$), and Naive 7D ($\text{MAE} = 29.26\text{ EUR/MWh}$). Notably, averaging the overly deep negative midday dip predicted by NG-RC linear with the more conservative trajectory of NG-RC quadratic enables the ensemble to track the midday minimum almost exactly.

    \item[\textbf{(e) Mean day -- NG-RC linear (Day 255)}] (Fig.~\ref{fig:ngrc_qualitative_examples}~(e)) Starting near $20\text{ EUR/MWh}$, the realized price climbs to a morning peak around $105\text{ EUR/MWh}$, settles into a broad, slightly negative midday plateau, and surges to an evening peak of roughly $155\text{ EUR/MWh}$. XGBoost ($\text{MAE} = 16.93\text{ EUR/MWh}$) and NG-RC linear ($\text{MAE} = 17.30\text{ EUR/MWh}$) deliver comparable, leading accuracy, substantially outperforming LEAR ($\text{MAE} = 25.74\text{ EUR/MWh}$) and Naive 7D ($\text{MAE} = 42.98\text{ EUR/MWh}$), by capturing the morning peak and tracking deep into the midday trough before moderately underpredicting the sharp evening spike.

    \item[\textbf{(f) Mean day -- NG-RC ensemble (Day 202)}] (Fig.~\ref{fig:ngrc_qualitative_examples}~(f)) The realized price exhibits a morning peak near $127\text{ EUR/MWh}$ followed by an unusually shallow midday dip that remains above $85\text{ EUR/MWh}$ before reaching a moderate evening peak around $123\text{ EUR/MWh}$. All NG-RC variants anticipate a more pronounced midday drop to $40\text{--}55\text{ EUR/MWh}$, whereas Naive 7D ($\text{MAE} = 15.90\text{ EUR/MWh}$) preserves higher midday levels and edges out the NG-RC models on this specific day. Within the NG-RC family, however, the ensemble ($\text{MAE} = 16.79\text{ EUR/MWh}$) still improves upon both NG-RC quadratic ($\text{MAE} = 18.23\text{ EUR/MWh}$) and NG-RC linear ($\text{MAE} = 19.66\text{ EUR/MWh}$) by moderating the linear model's deeper midday underprediction and evening overshoot.
\end{description}

\subsection*{Outlier Analysis}
\label{sec:outlier_analysis}

Forecasting accuracy deteriorated substantially across a subset of outlier days, reaching a maximum error on day 20 with an MAE of 85.69~EUR/MWh. This section outlines fundamental explanatory mechanisms to characterize the underlying real-world data-generating process.
From a diagnostic standpoint, extreme prediction errors can be classified into \textit{data-driven (coincident) failures}, wherein all benchmark models exhibit simultaneous performance degradation due to unprecedented out-of-distribution regimes or unanticipated market conditions, and \textit{model-specific (non-coincident) failures}, wherein individual architectures underperform while competing models maintain comparatively high accuracy.
A cross-model comparison of the ten highest-error prediction days reveals only partial overlap among NG-RC, LEAR, and XGBoost. This divergence indicates an opportunity for future research to mitigate severe outlier errors through multi-model ensembling techniques~\cite{bordignon2013combining}.
Conversely, instances of coincident failures are observed on days 15, 20, 182, and 329, on which every evaluated model severely mispredicted the price spikes.
Such pronounced discrepancies are associated with meteorological phenomena, such as cold snaps and prolonged \textit{Dunkelflauten} (periods characterized by concurrent wind lulls and dense overcast or fog that suppress renewable generation)~\cite{ruhnau2022dunkelflaute}, as well as geopolitical events, commodity market turbulence, and broader exogenous macroeconomic shocks~\cite{maciejowska2014_shock, weron2014electricity}.
From an auction-dynamics perspective, extreme upward price spikes in the German-Luxembourg (DE-LU) day-ahead electricity market arise when low-cost renewable generation declines sharply during periods of elevated demand, forcing the power system to rely on expensive fossil-fuel backup plants along the steep upper segment of the \textit{merit order}~\cite{pape2016fundamentals, sensfuss2008merit, ketterer2014impact}. Under nominal conditions, cross-border electricity trading attenuates localized weather-induced fluctuations~\cite{newbery2016benefits}. However, when adverse meteorological conditions affect large parts of Europe concurrently, import buffers are exhausted and anomalous price levels emerge~\cite{acer2025mmr}. 
We use four representative outlier days in our test set (2025) to exemplify the primary physical and market mechanisms that may be driving these price surges. Note that within the scope of this work these possible explanations for the unusual day-ahead price dynamics remain physically grounded hypotheses rather than definitive causal attributions.

\begin{figure}[htbp]
    \centering
    \subfloat[Day 15 (Wednesday, 15 January 2025): onset of a winter \textit{Dunkelflaute}\label{fig:outlier_day15}]{%
        \includegraphics[width=0.48\textwidth]{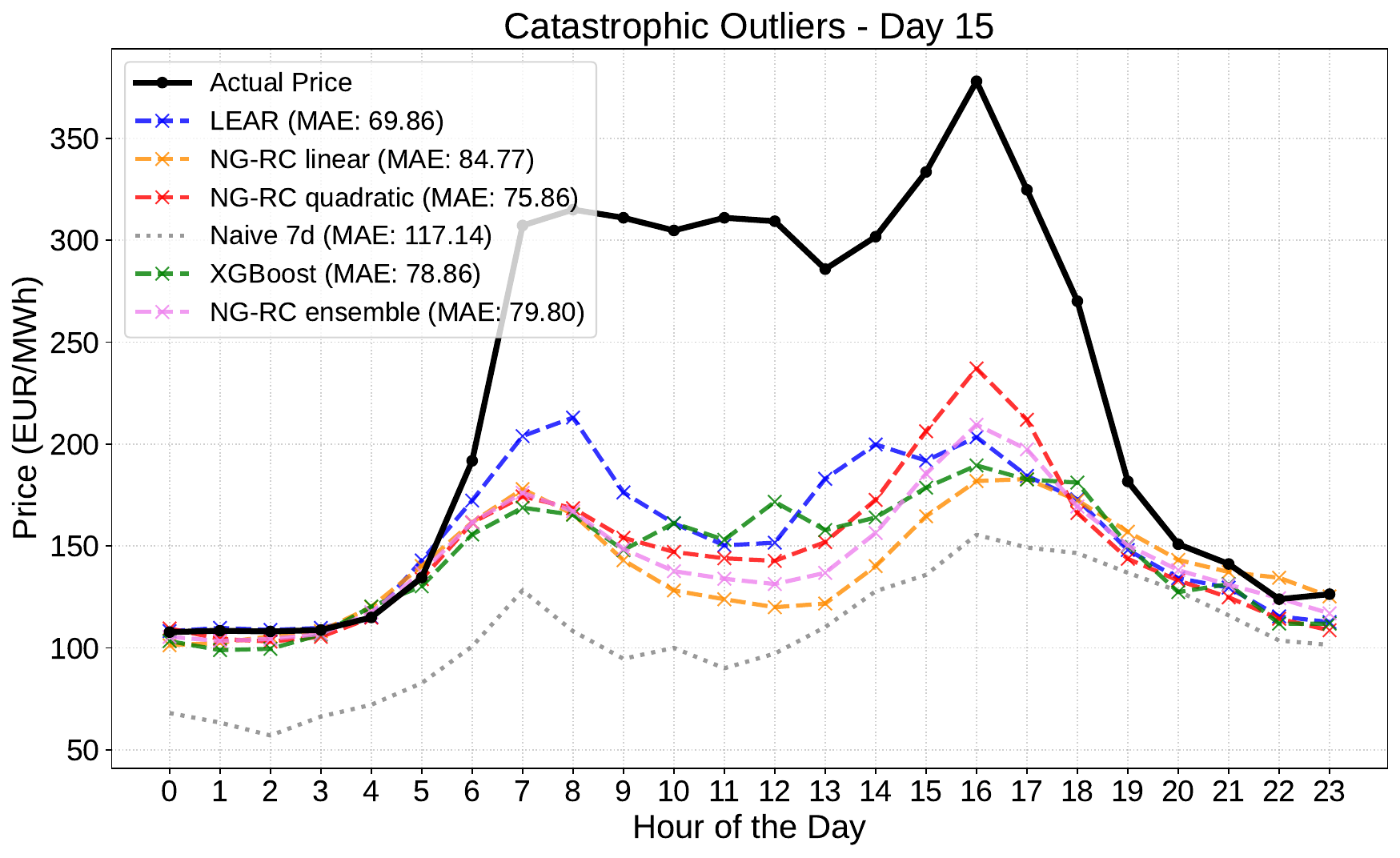}%
    }\hfill
    \subfloat[Day 20 (Monday, 20 January 2025): prolonged \textit{Dunkelflaute} and annual peak\label{fig:outlier_day20}]{%
        \includegraphics[width=0.48\textwidth]{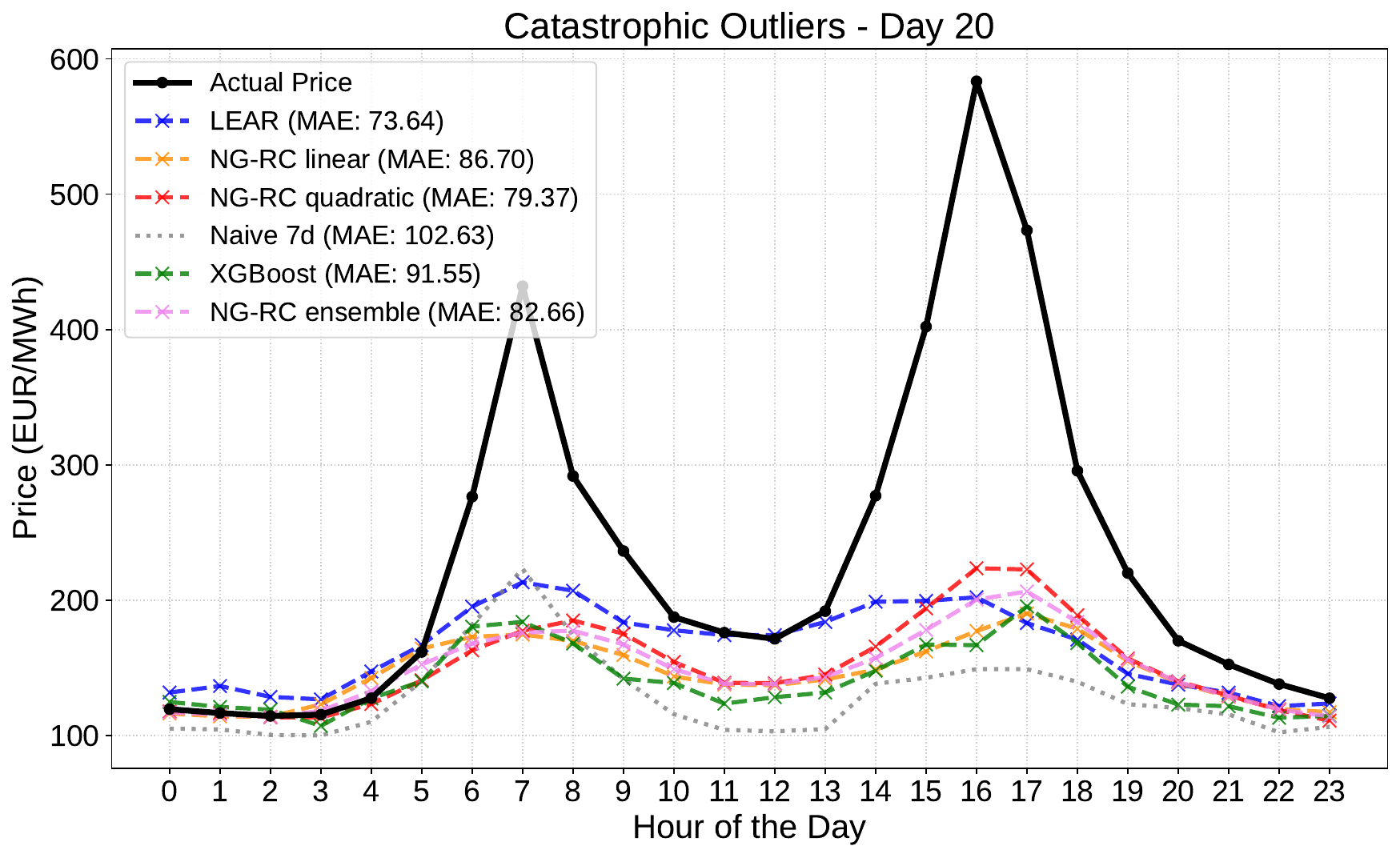}%
    }

    \vspace{0.5em}

    \subfloat[Day 182 (Tuesday, 1 July 2025): summer heatwave and sunset solar drop-off\label{fig:outlier_day182}]{%
        \includegraphics[width=0.48\textwidth]{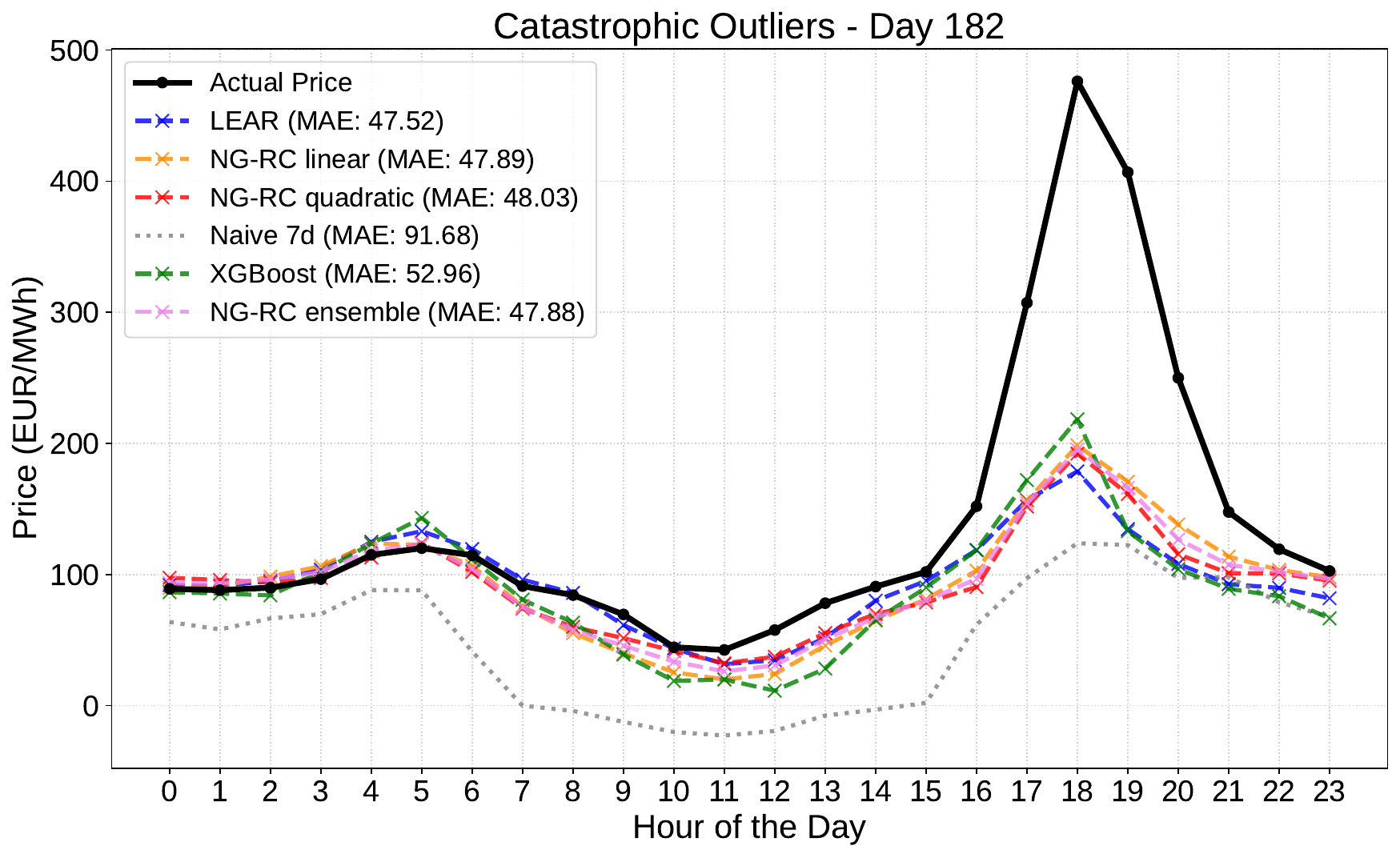}%
    }\hfill
    \subfloat[Day 329 (Tuesday, 25 November 2025): \textit{Dunkelflaute}\label{fig:outlier_day329}]{%
        \includegraphics[width=0.48\textwidth]{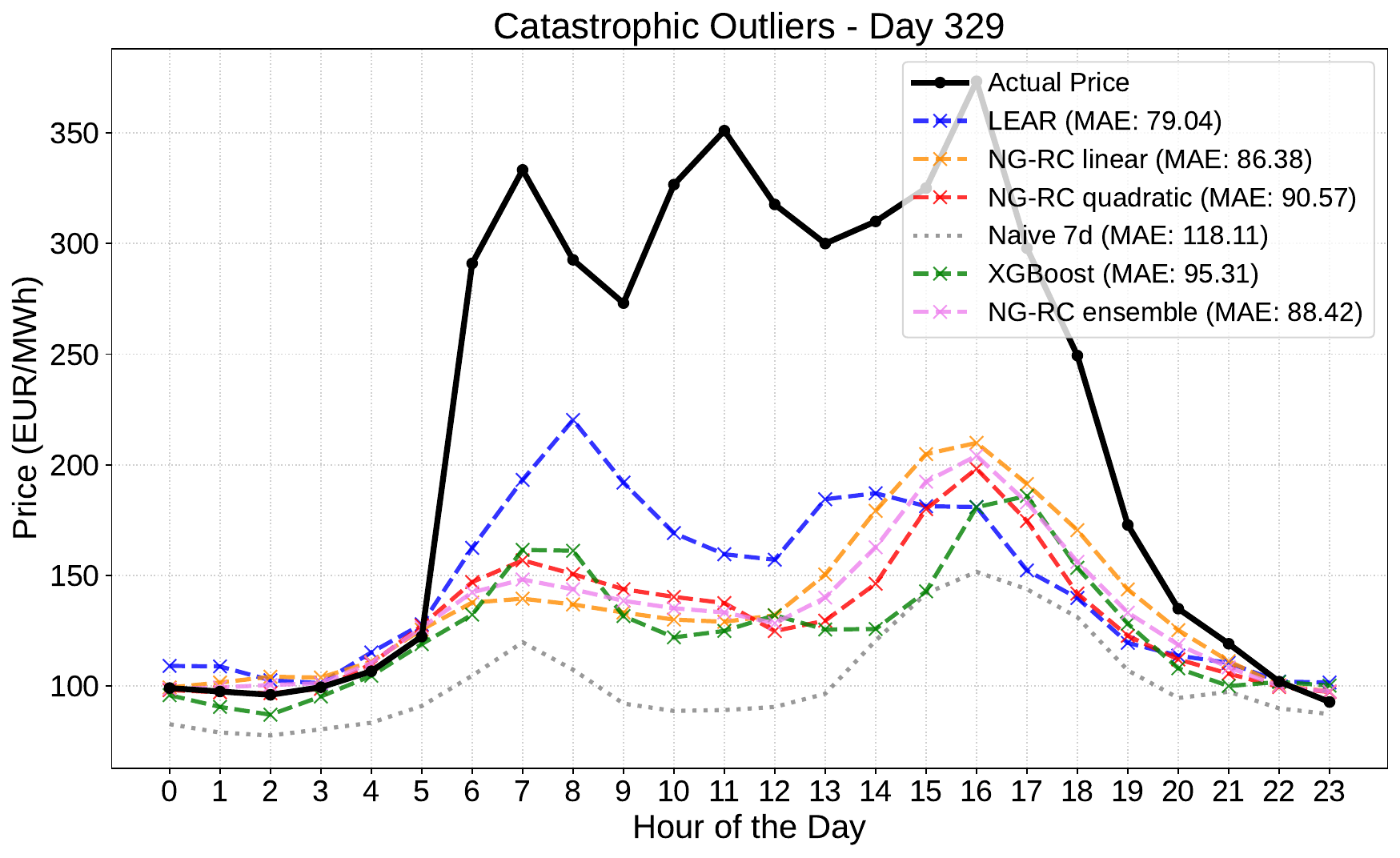}%
    }
    \caption{Performance across the four 2025 electricity price outlier days.}
    \label{fig:outlier_days_grid}
\end{figure}

\begin{description}
    \item[\textbf{(a) Day 15 (Wednesday, 15 January 2025): onset of a winter \textit{Dunkelflaute}.}]
    Day-ahead electricity prices jumped to roughly 300~EUR/MWh as early as the 07:00 delivery hour and remained on an elevated daytime plateau before reaching an evening peak of 378.00~EUR/MWh (Fig.~\ref{fig:outlier_days_grid}~(a))~\cite{smard2025bnetza}. An abrupt overnight decline in wind generation (compare solar and wind generation in Germany for January 2025 in~\cite{burger2026fraunhofer}), initiating a week-long overcast, low-wind episode (\textit{Dunkelflaute}) across Central Europe~\cite{burger2026fraunhofer, entsoe2025transparency, smc2025dunkelflaute}, coincided with near-freezing winter temperatures that sustained high weekday heating and commercial electricity demand~\cite{dwd2025cdc, copernicus2025era5}. As mid-January solar generation is still zero at 07:00, high expected residual load shifted the day-ahead market-clearing intersection onto the steep upper segment of the merit-order curve, requiring expensive gas- and coal-fired units to clear from the morning ramp onward~\cite{sensfuss2008merit, entsoe2025transparency}. Persistent cloud cover kept midday photovoltaic output too weak to displace these marginal thermal generators~\cite{dwd2025cdc, entsoe2025transparency}, preventing a midday price dip and rendering the evening peak, when modest afternoon solar generation faded alongside peak residential demand, an incremental surge atop an already tight daytime plateau. Simultaneously, European natural gas prices climbed toward 48--50~EUR/MWh following the expiration of the Russia-Ukraine gas transit agreement and rapid storage withdrawals~\cite{iea2025gas, gie2025agsi}, directly inflating the marginal bid costs of the gas-fired plants that anchored clearing prices throughout the day.

\item[\textbf{(b) Day 20 (Monday, 20 January 2025): climax of the \textit{Dunkelflaute} and annual peak.}]
    By the sixth consecutive day of the January \textit{Dunkelflaute}, day-ahead prices attained their 2025 annual maximum of 583.40~EUR/MWh during the Monday evening demand peak (17:00--18:00~CET; Fig.~\ref{fig:outlier_days_grid}~(b))~\cite{smard2025bnetza}. Multi-day wind lulls compound over time (compare solar and wind generation in Germany for January 2025 in~\cite{burger2026fraunhofer}), while higher daytime solar generation temporarily depressed mid-day electricity prices. Short-term flexibility buffers such as pumped-hydro storage became progressively depleted~\cite{ruhnau2022dunkelflaute}. As concurrent pan-European near-zero temperatures~\cite{c3s2025jan} elevated power demand across neighboring countries~\cite{acer2025mmr}, compounded by multi-month high gas prices ($\approx$~50~EUR/MWh)~\cite{ec2025quarterly}, cross-border imports were insufficient to alleviate the evening bottleneck.

\item[\textbf{(c) Day 182 (Tuesday, 1 July 2025): summer heatwave and sunset solar drop-off.}]
    In contrast to winter outliers driven by prolonged wind lulls, the July spike demonstrates how pronounced intraday variations in solar generation induce evening supply scarcity (Fig.~\ref{fig:outlier_days_grid}~(c)). Around noon, high German solar output ($\approx$50\,GW) saturated the grid and depressed prices near zero~\cite{burger2026fraunhofer}. Following sunset during calm wind conditions, however, prices increased from near zero to over 400~EUR/MWh~\cite{smard2025bnetza, entsoe2025transparency}. Concurrently, a severe heatwave ($>$32\,$^\circ$C in Germany and $>$40\,$^\circ$C in Southern and Western Europe) sustained elevated evening air-conditioning demand (fourth-warmest July in the record) while high river temperatures necessitated thermal deratings at French nuclear plants~\cite{ember2025heatwave, copernicus2025era5}, leaving expensive peak-load gas turbines to set the market price~\cite{acer2025mmr}.

\item[\textbf{(d) Day 329 (Tuesday, 25 November 2025): \textit{Dunkelflaute}.}]
    Despite moderate spot gas prices ($\approx$32~EUR/MWh)~\cite{ec2025quarterly}, day-ahead prices remained elevated from the 07:00~CET morning ramp through the evening peak (Fig.~\ref{fig:outlier_days_grid}~(d)), driven by a late-November \textit{Dunkelflaute}~\cite{burger2026fraunhofer, copernicus2025era5}. Concurrent cold weather, persistently low wind speeds and reduced daytime solar generation (compare solar and wind generation in Germany for November 2025 in~\cite{burger2026fraunhofer}) coincided with high weekday industrial and commercial load, tightening the supply margin across the entire day and culminating in a sharp evening surge once residual solar output dropped to zero at sunset~\cite{smard2025bnetza}.
\end{description}

\subsection*{Hyperparameter Sensitivity}

To evaluate parameter robustness, we analyze the validation error distributions obtained during dynamic feature optimization and hyperparameter tuning, where all candidate configurations were trained on the 2023 dataset and evaluated on the 2024 validation set.

\begin{figure}[htbp]
    \centering
    \includegraphics[width=\textwidth,height=0.44\textheight,keepaspectratio]{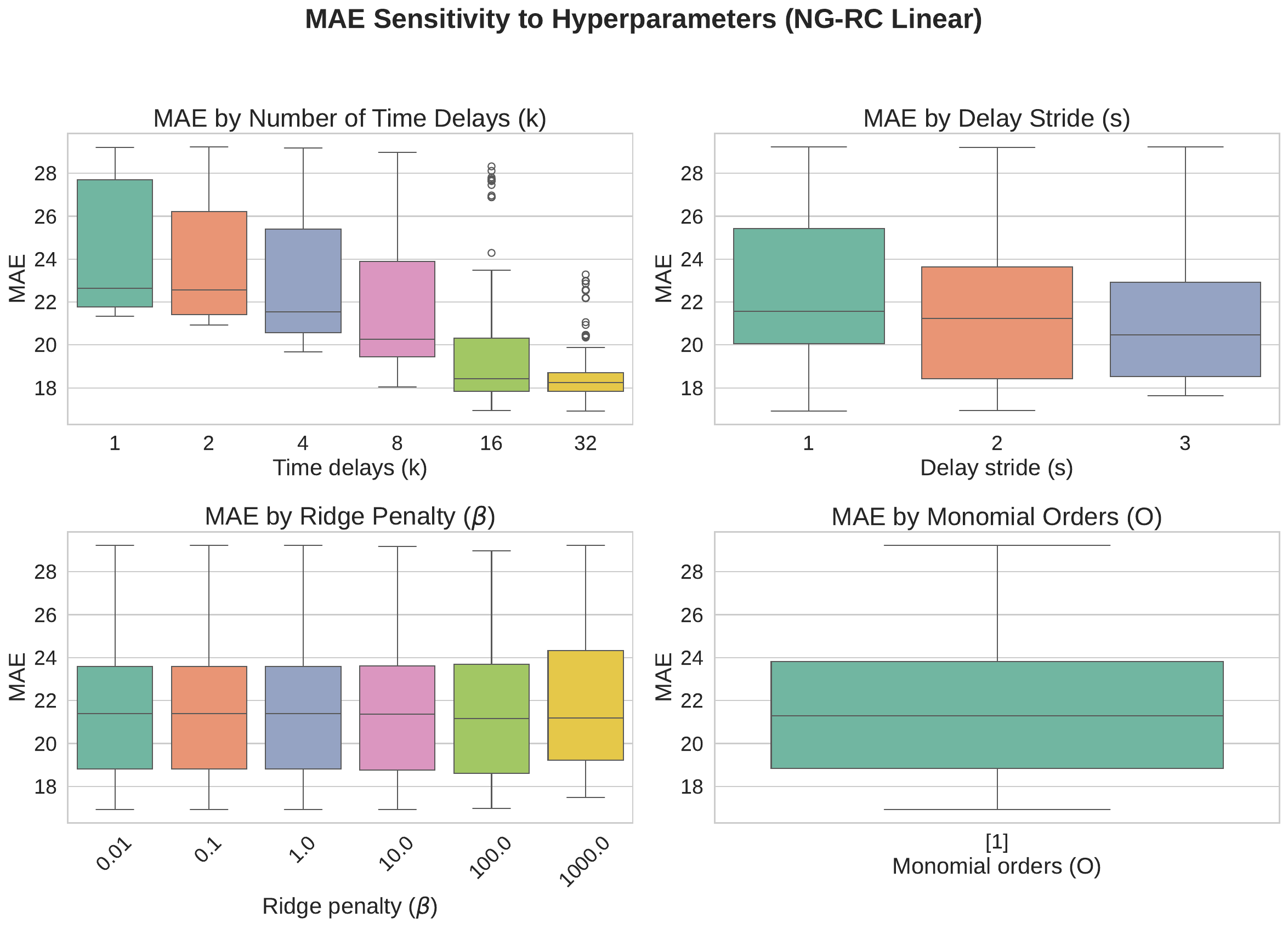}
    \caption{Validation MAE distributions across the hyperparameter search space for NG-RC linear (trained on 2023, validated on 2024).}
    \label{fig:ngrc_linear_hyperparam_sensitivity}
\end{figure}

\begin{figure}[htbp]
    \centering
    \includegraphics[width=\textwidth,height=0.44\textheight,keepaspectratio]{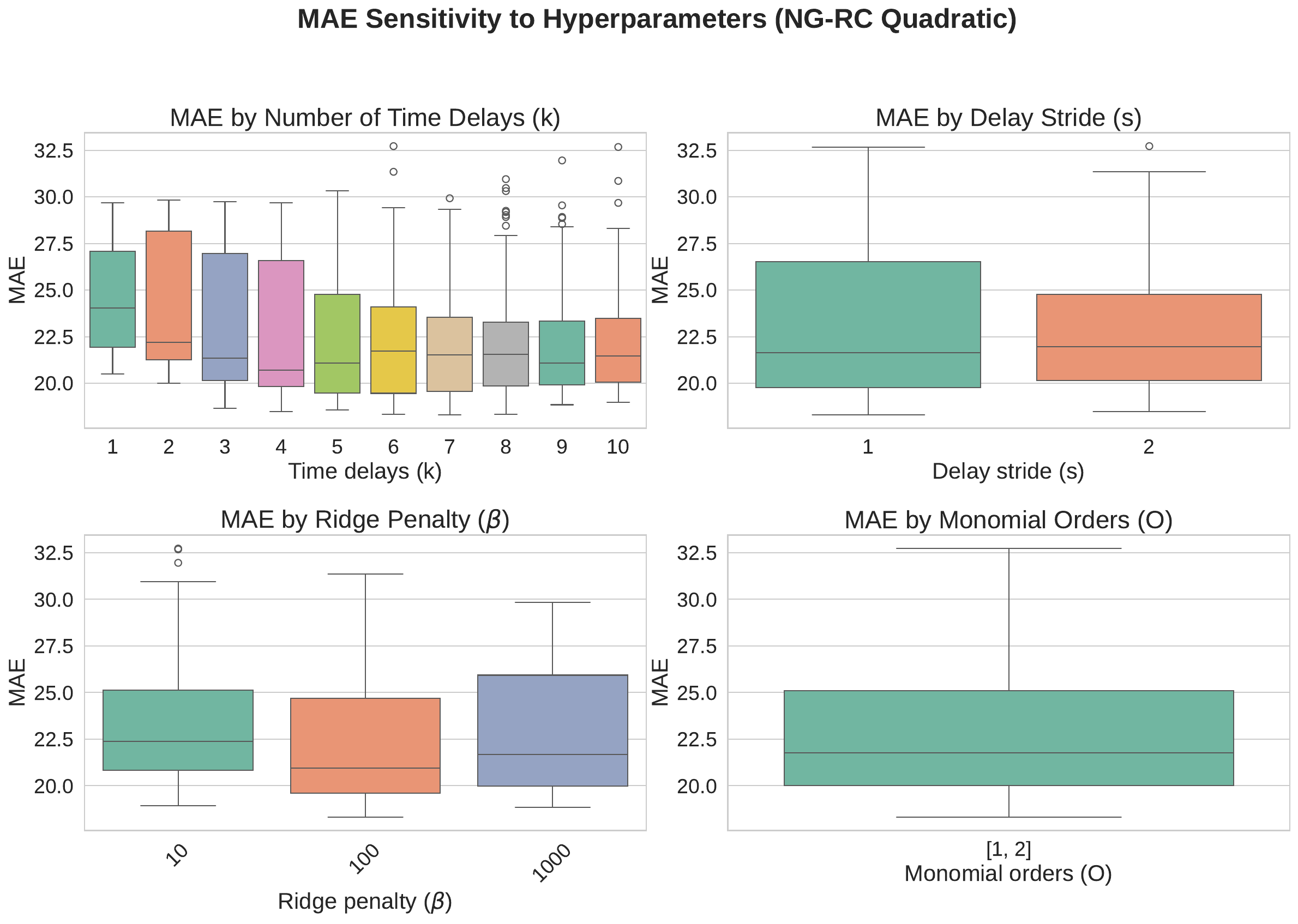}
    \caption{Validation MAE distributions across the hyperparameter search space for NG-RC quadratic (trained on 2023, validated on 2024).}
    \label{fig:ngrc_quadratic_hyperparam_sensitivity}
\end{figure}

\begin{description}
    \item[\textbf{(a) NG-RC Linear Hyperparameter Sensitivity}] (Fig.~\ref{fig:ngrc_linear_hyperparam_sensitivity}) The validation error distributions reveal that the linear architecture is governed primarily by its temporal memory horizon rather than regularization strength:
    \begin{itemize}
        \item \emph{History length/number of time delays ($k$):} Performance improves monotonically as $k$ increases from $1$ to $32$. The median validation MAE decreases from approximately $22.7\text{ EUR/MWh}$ at $k=1$ to $18.3\text{ EUR/MWh}$ at $k=32$, accompanied by a substantial contraction in error spread between $k=16$ and $k=32$ (spanning roughly $17.8\text{--}18.7\text{ EUR/MWh}$ at $k=32$). This confirms that capturing multi-hour and diurnal inertia yields essential predictive power.
        \item \emph{Skip-size/delay stride ($s$):} Increasing $s$ from $1$ to $3$ lowers the median MAE slightly (from $\approx 21.6$ to $20.5\text{ EUR/MWh}$), as wider sub-sampling steps expand the effective lookback span ($k \cdot s$) for configurations with small $k$. However, fine-grained sampling ($s=1$) achieves the lowest minimum errors ($\approx 16.9\text{ EUR/MWh}$) once paired with sufficiently large $k$.
        \item \emph{Regularization/ridge penalty ($\beta$):} The linear model exhibits strong robustness across five orders of magnitude ($\beta \in [0.01, 100]$), maintaining a nearly flat median MAE around $21.2\text{--}21.4\text{ EUR/MWh}$ and an invariant minimum error floor near $16.9\text{ EUR/MWh}$. Mild degradation occurs only at $\beta = 1000$, where over-penalization raises the upper quartile to $\approx 24.3\text{ EUR/MWh}$.
        \item \emph{Feature space orders/monomial orders ($O=[1]$):} Across the entire linear configuration grid, validation MAE spans roughly $16.9$ to $29.1\text{ EUR/MWh}$ with an overall median of $21.3\text{ EUR/MWh}$.
    \end{itemize}

    \item[\textbf{(b) NG-RC Quadratic Hyperparameter Sensitivity}] (Fig.~\ref{fig:ngrc_quadratic_hyperparam_sensitivity}) Introducing second-order polynomial terms ($O=[1, 2]$) shifts the sensitivity profile toward shorter memory windows and heightened dependence on ridge regularization:
    \begin{itemize}
        \item \emph{History length/number of time delays ($k$):} Validation MAE decreases from $k=1$ (median $\approx 24.0\text{ EUR/MWh}$) to an optimal median around $k=4\text{--}5$ ($\approx 20.7\text{--}21.1\text{ EUR/MWh}$) before plateauing across $k \in [6, 10]$ (medians between $21.1$ and $21.7\text{ EUR/MWh}$, with lower whiskers reaching $\approx 18.5\text{ EUR/MWh}$ around $k=7\text{--}8$). Unlike the linear model, extending $k \ge 7$ introduces high-error outliers (up to $\approx 32.7\text{ EUR/MWh}$), driven by the combinatorial growth in quadratic feature dimensionality relative to the finite training sample size when regularization is weak.
        \item \emph{Skip-size/delay stride ($s$):} Aggregate performance is virtually insensitive to $s \in [1, 2]$ (medians of $\approx 21.8$ and $21.7\text{ EUR/MWh}$, respectively), though $s=1$ attains slightly lower minimum errors ($\approx 18.5\text{ EUR/MWh}$).
        \item \emph{Regularization/ridge penalty ($\beta$):} In sharp contrast to the linear case, the quadratic model displays a distinct U-shaped sensitivity to $\beta$. Weak regularization ($\beta = 10$) leads to overfitting and high-variance outliers (median $\approx 22.4\text{ EUR/MWh}$, upper outliers up to $\approx 32.7\text{ EUR/MWh}$), whereas $\beta = 100$ achieves the optimal bias-variance balance (median $\approx 20.9\text{ EUR/MWh}$, minimum $\approx 18.5\text{ EUR/MWh}$). Increasing $\beta$ further to $1000$ degrades accuracy (median $\approx 21.7\text{ EUR/MWh}$, upper quartile rising to $\approx 25.9\text{ EUR/MWh}$).
        \item \emph{Feature space orders/monomial orders ($O=[1, 2]$):} Validation MAE ranges from $\approx 18.5$ to $32.7\text{ EUR/MWh}$ with an overall median of $21.8\text{ EUR/MWh}$.
    \end{itemize}
\end{description}

\subsection*{Computational Efficiency}

A critical advantage of NG-RC over deep learning methodologies is its extreme computational speed during training and inference, arising from the linear ridge regression readout solver. Table~\ref{tab:computational_time} compares the model creation and training execution time (mean $\pm$ standard deviation) of NG-RC, XGBoost, and LEAR, measured locally across 10 independent runs on standard single-node CPU hardware without GPU acceleration, code vectorization, or parallelization optimizations, against the published runtime of the heavy-weight LEM-KF-RNN benchmark~\cite{benamor2025recurrent}. As the LEM-KF-RNN runtime of 617.98\,s was recorded on a GPU-accelerated machine, the resulting speedup of more than $850\times$ for linear NG-RC ($0.72 \pm 0.19$\,s) represents a conservative lower bound relative to CPU-only execution, alongside a $118\times$ to $120\times$ speedup over the locally benchmarked XGBoost and LEAR baselines. Moreover, even the higher-order NG-RC quadratic ($10.54 \pm 0.97$\,s) and NG-RC ensemble ($0.72 + 10.54 = 11.26$\,s, combining the linear and quadratic runtimes) variants achieve roughly $7.6\times$ to $8.2\times$ faster training than XGBoost and LEAR, and over $54\times$ speedup relative to LEM-KF-RNN.

\begin{table}[htbp]
\centering
\caption{Training computational complexity benchmark (mean $\pm$ standard deviation).}
\label{tab:computational_time}
\setlength{\tabcolsep}{12pt}
\begin{tabular}{l r}
\toprule
Model Architecture & Model Creation / Training Time (s) \\
\midrule
\textbf{NG-RC linear (ours)} & \textbf{0.72 $\pm$ 0.19} \\
\textbf{NG-RC quadratic (ours)} & 10.54 $\pm$ 0.97 \\
\textbf{NG-RC ensemble (ours)} & 11.26$^{\text{b}}$ \\
XGBoost & 85.26 $\pm$ 1.49 \\
LEAR & 86.33 $\pm$ 2.05 \\
LEM-KF-RNN~\cite{benamor2025recurrent}$^{\text{a}}$ & 617.98 \\
\bottomrule
\end{tabular}

\vspace{4pt}
\parbox{0.78\linewidth}{\footnotesize $^{\text{a}}$Taken from the published benchmark setup of Ben Amor and Ziel~\cite{benamor2025recurrent}, evaluated on GPU-accelerated hardware. All other models were timed on single-node CPU hardware.\\
$^{\text{b}}$Sum of sequential linear ($0.72\,\text{s}$) and quadratic ($10.54\,\text{s}$) training times.}
\end{table}

\section*{\label{sec:conclusions} Conclusions and Outlook}

In this work, we introduced next-generation reservoir computing (NG-RC) for day-ahead electricity price forecasting. To accommodate the pronounced volatility and structural regime shifts of wholesale power spot markets, we developed a joint forward feature-selection and hyperparameter grid-search pipeline. Starting from 30 candidate input variables strictly aligned with the day-ahead gate-closure cutoff, the optimization framework revealed distinct structural regimes for linear and nonlinear formulations: the flagship \textbf{NG-RC linear} model converged on a compact subset of 16 features paired with a medium-term memory window ($k=32$, $s=1$, $O=[1]$, $\beta=10$), whereas the \textbf{NG-RC quadratic} extension selected 10 features over a shorter lookback horizon with stronger regularization ($k=7$, $s=1$, $O=[1, 2]$, $\beta=100$).

Evaluated on an unseen 2025 out-of-sample test set adhering to established EPF benchmarking standards, static \textbf{NG-RC linear} demonstrated strong predictive accuracy, achieving an overall MAE of 17.32~EUR/MWh ($\text{rMAE} = 0.53$), an RMSE of 26.96~EUR/MWh ($\text{rRMSE} = 0.55$), an sMAPE of 35.36\%, and a Directional Accuracy of 68.93\%. Across all error-magnitude metrics, linear NG-RC outperforms standard light-weight baselines (LEAR and XGBoost) while matching the accuracy of computationally intensive deep learning architectures. With a training runtime of 0.72~s on single-node CPU hardware, linear NG-RC trains 850 times faster than the referenced heavy-weight LEM-KF-RNN architecture, and around 120 times faster than LEAR or XGBoost. Furthermore, while the standalone \textbf{NG-RC quadratic} model yielded slightly higher errors ($\text{MAE} = 18.70\text{ EUR/MWh}$, $\text{RMSE} = 29.51\text{ EUR/MWh}$, training time $\approx 10.54\text{ s}$) yet remained competitive with standard benchmarks, combining the linear and quadratic formulations into an equally weighted \textbf{NG-RC ensemble} achieved the best overall performance across every error-magnitude metric ($\text{MAE} = 16.75\text{ EUR/MWh}$, $\text{rMAE} = 0.51$, $\text{RMSE} = 26.65\text{ EUR/MWh}$, $\text{sMAPE} = 34.69\%$, and $\text{DA} = 68.99\%$). These findings indicate that pairing a medium-term linear NG-RC with a short-term nonlinear NG-RC captures complementary market dynamics, although linear NG-RC remains the primary focus of this introductory work due to its sub-second execution and immediate practical deployability.

From an operational and industrial perspective, linear NG-RC addresses three major bottlenecks that prevent smaller utilities, aggregators, and end-users from adopting advanced forecasting models:
\begin{itemize}
    \item \textbf{Low mathematical and software barrier:} Because NG-RC relies on explicit time-delay features and analytical ridge regression rather than deep recurrent architectures, the entire model is transparent, reproducible, and straightforward for practitioners to understand and maintain without specialized deep-learning expertise.
    \item \textbf{Fast CPU execution:} Training in 0.72~s on off-the-shelf CPU hardware without GPU acceleration or parallelization eliminates cloud-compute overhead and allows rapid daily recalibration or deployment directly on resource-constrained edge devices, such as automated household and commercial energy management systems.
    \item \textbf{Open-data readiness:} Relying solely on publicly available market and weather data strictly aligned with the day-ahead gate-closure cutoff ensures immediate, low-cost reproducibility across market participants.
\end{itemize}

At the same time, several scope limitations of this initial study should be noted. First, all models were evaluated under a static 2023--2024 calibration without rolling-window retraining during test set evaluation to isolate baseline model behavior. In operational settings, linear NG-RC's 0.72~s runtime makes daily recalibration straightforward. Second, empirical validation focused on the German-Luxembourg (DE-LU) bidding zone, and comparisons against heavy-weight deep neural architectures relied on published benchmark results rather than unified multi-market runs with formal statistical significance testing. Third, to maintain focus on light-weight industrial readiness, the quadratic and ensemble NG-RC variants were evaluated without dedicated nonlinear feature pruning or optimized ensemble weighting, leaving a deeper exploration of higher-order architectures for subsequent work.

Finally, our outlier analysis shows that the largest forecast errors occur during compound meteorological anomalies, such as multi-day winter \textit{Dunkelflauten} and summer heatwaves with steep sunset solar ramps, that are underrepresented in finite historical training windows. Building on these findings, future work will pursue four main directions:
\begin{itemize}
    \item \textbf{Exogenous stress indicators and feature attribution:} Incorporating ensemble weather spread metrics (such as standard deviation or 10th--90th percentiles), cumulative energy-depletion proxies for pumped-hydro and battery storage during multi-day wind lulls, and weekly gas storage fill levels and withdrawal rates to capture fuel-scarcity risk, alongside more sophisticated feature-importance attribution techniques.
    \item \textbf{Tail-aware objectives and target reformulation:} Exploring sample-weighting schemes that emphasize high-residual-load hours to improve modeling of rare events, alongside reformulating the prediction target to forecast incremental price differences rather than absolute price levels.
    \item \textbf{Dynamic recalibration, benchmarking, and outlier mitigation:} Implementing daily rolling-window recalibration across multiple European and North American bidding zones, accompanied by more sophisticated hyperparameter optimization frameworks and formal statistical significance testing (such as the Diebold--Mariano test) in alignment with extended EPF benchmarking standards, while advancing outlier mitigation through anomaly detection and further identification of missing exogenous input signals to reduce catastrophic outliers.
    \item \textbf{Nonlinear NG-RC extensions, multi-horizon ensembling, and uncertainty quantification:} Conducting a dedicated follow-up investigation into higher-order nonlinear NG-RC architectures, including targeted feature selection, regularization strategies, and optimal weighting schemes for multi-horizon ensembles combining short-term nonlinear and medium-term linear NG-RC models, alongside dynamic ensembling with complementary algorithms (such as LEAR and XGBoost) to mitigate non-coincident outlier failures, probabilistic uncertainty quantification, and low-data regime sensitivity analyses.
\end{itemize}

\section*{Methods}\label{sec:methods}

To capture non-linear dynamics, sparse feature representations, and residual interactions in complex time series, this study implements a forecasting framework integrating next-generation reservoir computing~\cite{gauthier2021next} (via \texttt{scan}\footnote{\url{https://github.com/DLR-KI/scan}}), LASSO-Estimated AutoRegression~\cite{lago2021forecasting} (via \texttt{epftoolbox}\footnote{\url{https://github.com/jeslago/epftoolbox}}), and eXtreme Gradient Boosting~\cite{chen2016xgboost} (via \texttt{xgboost}\footnote{\url{https://github.com/dmlc/xgboost}}).

\subsection*{Reservoir Computing Foundations}
\label{subsec:rc}

\begin{figure}[htbp]
    \centering
    \includegraphics[width=\textwidth,height=0.82\textheight,keepaspectratio]{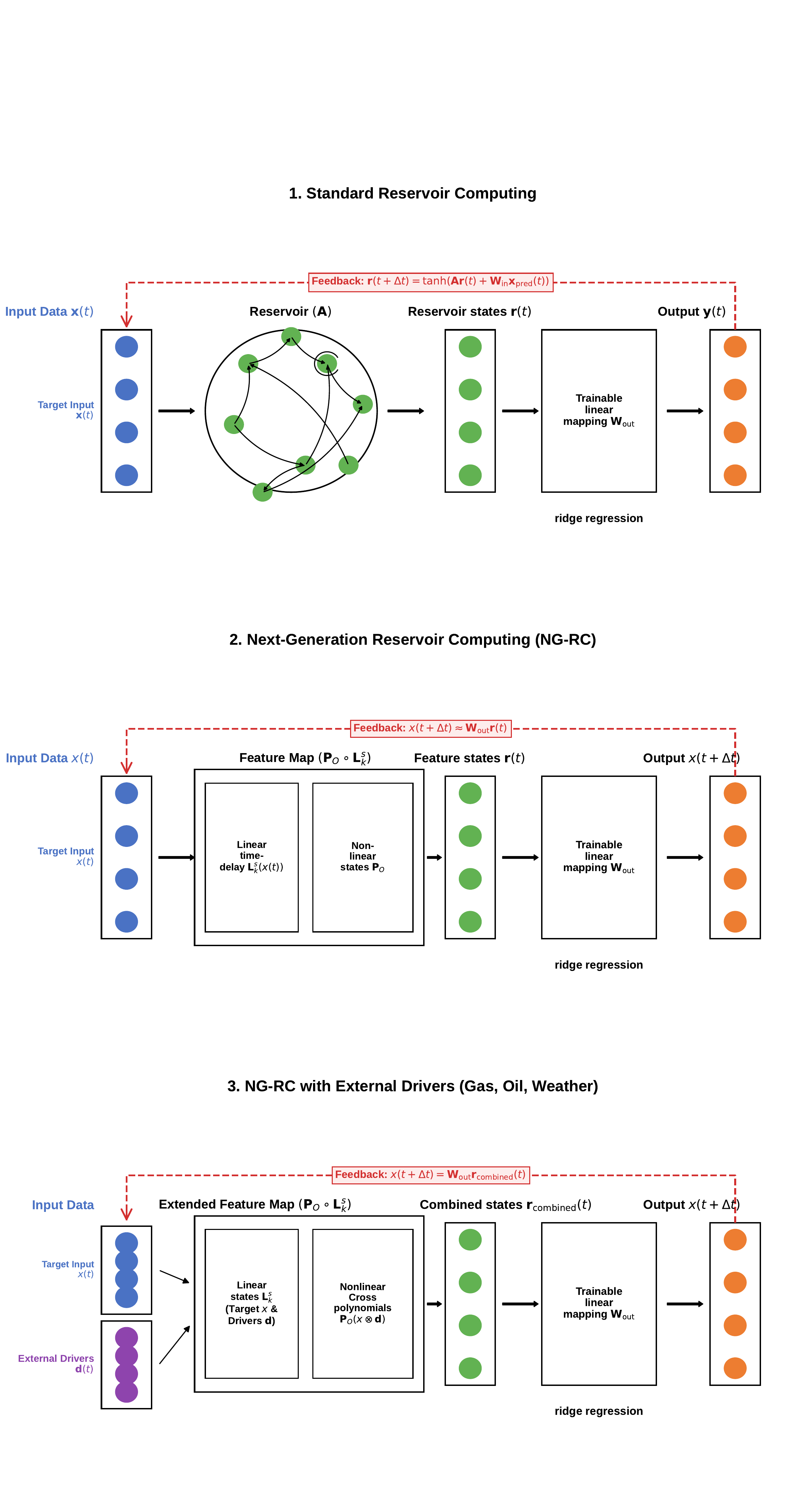}
    \caption{Overview of reservoir computing architectures.}
    \label{fig:rc_architecture}
\end{figure}

Traditional reservoir computing (RC) (see Fig.~\ref{fig:rc_architecture}) uses input signals $\mathbf{x}(t) \in \mathbb{R}^d$ as external drivers for a fixed, randomly generated, high-dimensional recurrent network. The reservoir $\mathbf{A} \in \mathbb{R}^{n \times n}$ is a random network of size $n$ with sparse connectivity, average node degree $\kappa$ and spectral radius $\rho$. The input transformation $\mathbf{W}_{\mathrm{in}} \in \mathbb{R}^{n \times d}$ is performed via a sparse random matrix with elements drawn from $[-1, 1]$, where each reservoir node connects to a single element of the input. 

Using $\tanh$ as the activation function, the reservoir state $\mathbf{r}(t)$ is advanced in time by one time step $t + 1$ using the previous state and input data $\mathbf{x}(t)$:
\begin{equation}
    \mathbf{r}(t + 1) = \tanh \left( \mathbf{A} \mathbf{r}(t) + \mathbf{W}_{\mathrm{in}} \mathbf{x}(t) \right).
\end{equation}
Input data $\mathbf{x}(t)$ may also undergo delay embedding parameterized by tuple $\tau$, which specifies the embedding dimension and respective time delays.

During training, the reservoir states $\mathbf{r}(t)$ are recorded and, following a common symmetry-breaking extension~\cite{herteux2020breaking}, combined with their element-wise squares to form an augmented readout vector $\tilde{\mathbf{r}}(t) = [\mathbf{r}(t), \mathbf{r}^2(t)]^\top$. The linear readout matrix $\mathbf{W}_{\mathrm{out}}$ is fitted via ridge regression against target output $\mathbf{y}_T(t)$:
\begin{equation}
    \mathbf{W}_{\mathrm{out}} = \arg\min_{\mathbf{W}_{\mathrm{out}}} \left\| \mathbf{W}_{\mathrm{out}} \tilde{\mathbf{r}}(t) - \mathbf{y}_T(t) \right\|^2 + \beta \left\| \mathbf{W}_{\mathrm{out}} \right\|^2,
\end{equation}
where $\beta \ge 0$ denotes the regularization parameter. Once trained, predicted output $\mathbf{y}(t)$ is obtained as:
\begin{equation}
    \mathbf{y}(t) = \mathbf{W}_{\mathrm{out}} \tilde{\mathbf{r}}(t).
\end{equation}
For multi-step autonomous prediction, the estimated output $\mathbf{y}(t)$ feeds recursively back as input to advance the state:
\begin{equation}
    \mathbf{r}(t + 1) = \tanh \left( \mathbf{A} \mathbf{r}(t) + \mathbf{W}_{\mathrm{in}} \mathbf{y}(t) \right).
\end{equation}

\subsection*{Next-Generation Reservoir Computing}
\label{subsec:ngrc}

Next-generation reservoir computing bypasses randomly initialized recurrent networks by constructing a feature vector from unique monomials of time-shifted input variables (see Fig.~\ref{fig:rc_architecture}), grounded in the formal equivalence between reservoir computing and non-linear vector autoregression~\cite{bollt2021, gauthier2021next}. Specifically, NVAR models multivariate time-series dynamics by expressing target outputs as a weighted sum of current and past observations alongside non-linear polynomial cross-terms of those lagged variables. Rooted in delay-coordinate embedding theory~\cite{embedology}, a finite window of time-delayed inputs suffices to reconstruct the underlying system state without explicitly evolving internal network dynamics. Crucially, because the resulting model remains linear in its trainable coefficients despite the non-linear feature expansion, the readout weights can still be obtained in closed form via ridge regression. Viewed from a reservoir computing perspective, NG-RC thus replaces the implicit fading memory of recurrent states with explicit time delays, and substitutes the random non-linear embedding with deterministic polynomial features. This eliminates random matrix initialization and extended warm-up phases while leaving only a small set of interpretable hyperparameters, such as the number of delays, step stride, and polynomial degree.

For a multivariate input time series $\mathbf{x}(t) \in \mathbb{R}^d$, $k$ observations separated by stride parameter $s$ time steps are concatenated into a linear delay state via the time-delay expansion operator $\mathbf{L}_k^s$:
\begin{equation}
    \mathbf{L}_k^s \bigl( \mathbf{x}(t) \bigr) = 
    \begin{pmatrix} 
        \mathbf{x}(t) \\ 
        \mathbf{x}(t - s) \\ 
        \vdots \\ 
        \mathbf{x}\bigl(t - (k-1)s\bigr) 
    \end{pmatrix} \in \mathbb{R}^{kd}.
\end{equation}

This linear time-delayed state is subsequently transformed into a higher-dimensional non-linear feature vector $\mathbf{r}(t)$ by applying a multiplication operator $\mathbf{P}_O$, which constructs unique monomials of specified orders $O$:
\begin{equation}
    \mathbf{r}(t) = \mathbf{P}_O \Bigl( \mathbf{L}_k^s \bigl( \mathbf{x}(t) \bigr) \Bigr).
\end{equation}
For example, for a scalar input ($d = 1$), expanding a time-delay state with $k=2$ and $s=3$ under polynomial orders $O = [1, 2]$ yields:
\begin{equation}
    \mathbf{P}_{O=[1,2]} \left( \begin{pmatrix} x(t) \\ x(t - 3) \end{pmatrix} \right) = 
    \begin{pmatrix} 
        x(t) \\ 
        x(t - 3) \\ 
        x(t)^2 \\ 
        x(t - 3)^2 \\ 
        x(t) x(t - 3) 
    \end{pmatrix}.
\end{equation}

The resulting feature vectors $\mathbf{r}(t)$ are mapped to the predicted target electricity price $\hat{y}(t) \in \mathbb{R}$ via a linear readout:
\begin{equation}
    \hat{y}(t) = \mathbf{W}_{\mathrm{out}} \mathbf{r}(t),
\end{equation}
which approximates the ground-truth day-ahead auction price $y(t)$ at target timestamp $t$.

As in classical RC, the readout weights $\mathbf{W}_{\mathrm{out}}$ are obtained in closed form via ridge regression with regularization parameter $\beta$, using $\mathbf{r}(t)$ in place of $\tilde{\mathbf{r}}(t)$ and the realized day-ahead spot price $y(t)$ as the training target.

The NG-RC architecture implemented via the \texttt{scan} Python package is parameterized by four primary hyperparameters:
\begin{itemize}
    \item \textbf{Number of time delays ($k \in \mathbb{N}^+$):} Sets the number of lagged observations expanded by $\mathbf{L}_k^s$, defining short-term memory length.
    \item \textbf{Delay stride ($s \in \mathbb{N}^+$):} Specifies the sampling interval between consecutive historical observations.
    \item \textbf{Monomial orders ($O$):} Defines the specific non-linear polynomial degrees (e.g., $O=[1]$ for standard linear VAR, or $O=[1, 2]$ for quadratic cross-terms) generated by $\mathbf{P}_O$.
    \item \textbf{Ridge penalty ($\beta \ge 0$):} Penalizes large output weights during matrix inversion to prevent overfitting.
\end{itemize}

\subsection*{LASSO-Estimated AutoRegressive Model}
\label{subsec:lear}

Linear baseline forecasting and automated feature selection are conducted using the LASSO-Estimated AutoRegressive (LEAR) model implemented in \texttt{epftoolbox}~\cite{lago2021forecasting}. For hour $h \in \{1, \dots, 24\}$ on day $d$, the target price $p_{d, h}$ is modeled over regressor vector $\mathbf{X}_{d, h} \in \mathbb{R}^N$ as:
\begin{equation}
    p_{d, h} = \boldsymbol{\theta}_h^\top \mathbf{X}_{d, h} + \varepsilon_{d, h},
\end{equation}
where $\boldsymbol{\theta}_h \in \mathbb{R}^N$ denotes the hourly parameter vector and $\varepsilon_{d, h}$ is an additive zero-mean error term ($\mathbb{E}[\varepsilon_{d, h}] = 0$) with finite variance capturing unmodeled price fluctuations. The parameters $\boldsymbol{\theta}_h$ are estimated via a LASSO regression objective over a rolling calibration window of $M$ days:
\begin{equation}
    \hat{\boldsymbol{\theta}}_h = \arg\min_{\boldsymbol{\theta}_h} \left\{ \frac{1}{2 M} \sum_{m=1}^M \left( p_{m, h} - \boldsymbol{\theta}_h^\top \mathbf{X}_{m, h} \right)^2 + \lambda_h \sum_{j=1}^N |\theta_{h, j}| \right\},
\end{equation}
where $\lambda_h \ge 0$ controls the LASSO regularization strength.

Key hyperparameters governing LEAR performance include:
\begin{itemize}
    \item \textbf{Calibration window length ($M \in \mathbb{N}^+$):} Dictates historical training window size (in days), balancing structural stationarity against estimation variance.
    \item \textbf{Regularization parameter ($\lambda_h \ge 0$):} Controls the LASSO penalty magnitude, shrinking uninformative autoregressive and exogenous coefficients strictly to zero to enforce model parsimony.
\end{itemize}

\subsection*{Extreme Gradient Boosting}
\label{subsec:xgboost}

For non-linear tree-based benchmarking, we employ eXtreme Gradient Boosting (XGBoost)~\cite{chen2016xgboost}, a scalable gradient-boosted decision tree ensemble. Rather than fitting a single complex predictor, XGBoost constructs an additive sequence of $K$ regression trees, where each subsequent tree is trained to correct the residual prediction errors of the preceding ensemble, scaled by a learning rate $\eta$. At each boosting iteration, trees are grown greedily by selecting feature splits that maximize net loss reduction under a second-order Taylor approximation of a regularized objective function. This objective balances training accuracy against model complexity by penalizing both the addition of new terminal leaves (via $\gamma$) and large leaf weight magnitudes (via $\lambda$), mitigating overfitting on noisy price dynamics.

Model training is governed by five key structural hyperparameters:
\begin{itemize}
    \item \textbf{Number of estimators ($K \in \mathbb{N}^+$, \texttt{n\_estimators}):} Sets the maximum count of sequential boosting iterations.
    \item \textbf{Learning rate ($\eta \in (0, 1]$, \texttt{learning\_rate}):} Scales step contributions of newly added trees to prevent variance overshoot.
    \item \textbf{Maximum tree depth ($d_{\max} \in \mathbb{N}^+$, \texttt{max\_depth}):} Constrains individual tree depth to control high-order feature interaction capacity.
    \item \textbf{Minimum split gain ($\gamma \ge 0$, \texttt{gamma}):} Defines the minimum loss reduction required to instantiate a leaf split.
    \item \textbf{Leaf regularization ($\lambda \ge 0$, \texttt{reg\_lambda}):} Applies ridge regularization to leaf weights to penalize extreme node predictions.
\end{itemize}

\subsection*{\label{sec:data} Data Set}
\begin{figure}[htbp]
  \centering
  \includegraphics[width=\linewidth]{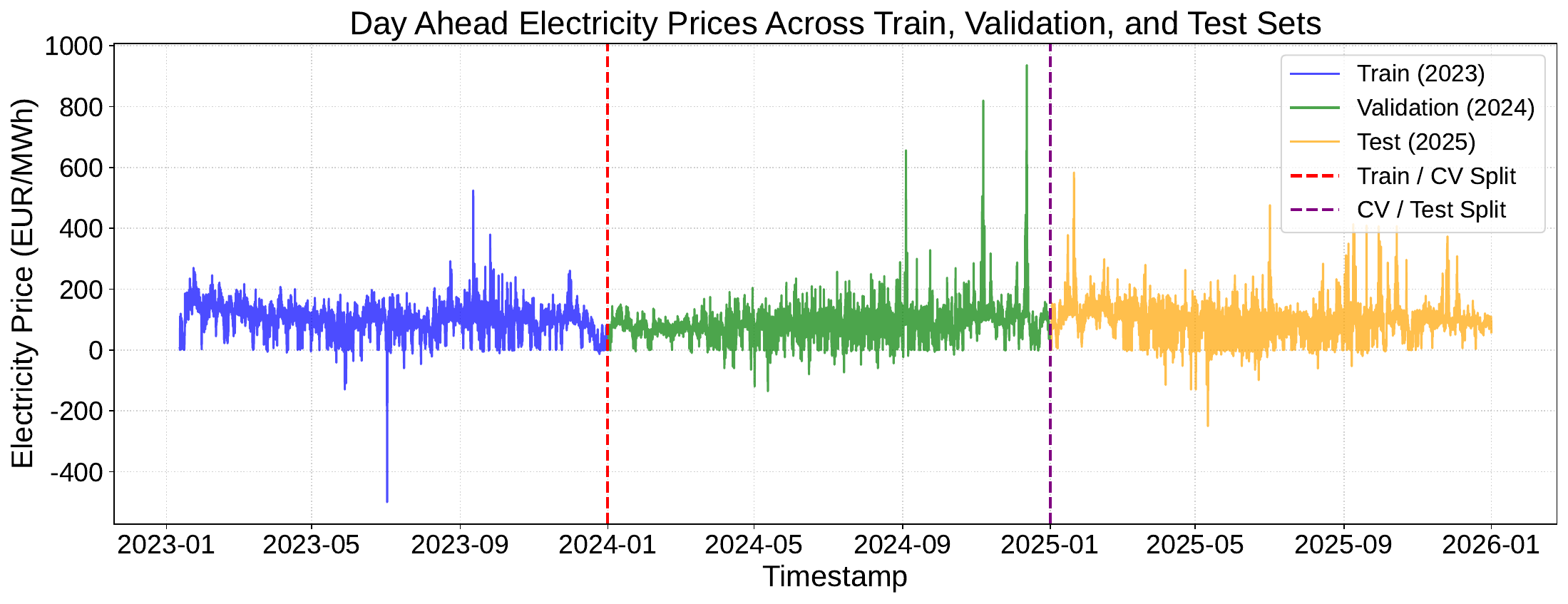}
  \caption{Day-ahead electricity spot prices.}
  \label{fig:price_splits}
\end{figure}

This study relies exclusively on publicly available data. Accordingly, proprietary official transmission system operator (TSO) intraday updates are excluded, and each model selects or weights predictors from this shared feature pool according to its architecture.
The whole dataset covers data from January 2023 to December 2025 in hourly resolution (Fig.~\ref{fig:price_splits}).
Following EPF best practices~\cite{lago2021forecasting}, the entire year of 2025 is set aside as the test set to meet the recommended minimum one-year evaluation period. Placed at the end of the dataset, the test set strictly maintains chronological separation from the training and cross-validation data without any overlap. 
Although earlier historical data are available, restricting calibration to two years yields stronger generalization because market dynamics evolve continuously with renewable capacity expansion, whereas 2021--2022 was distorted by extraordinary price spikes and volatility during the European energy crisis~\cite{fabra2023reforming}. 

The target variable is the hourly day-ahead spot price of the German-Luxembourg (DE-LU) bidding zone, cleared under the European single day-ahead coupling~\cite{pandit2026}.
All inputs respect an information cutoff before the 12:00 CET gate closure. Hence, only data available at forecast time enters the models and look-ahead bias is avoided.

\subsection*{Data Sources}
Day-ahead prices, system load, wind, solar generation and CO$_2$ and gas prices are taken from the SMARD market data platform via Fraunhofer Energy-Charts~\cite{energycharts2026}.
Historical day-ahead weather forecasts (wind speed, solar irradiance, temperature) are retrieved from the Open-Meteo Historical Forecast API for eight German weather stations~\cite{openmeteo2022}.
Official ENTSO-E day-ahead load and renewable generation forecasts are deliberately not used, since their publication times cannot be verified against the day-ahead cutoff~\cite{pandit2026}.

\definecolor{colTargetHdr}{HTML}{D9DCE2}
\definecolor{colTarget}{HTML}{F2F3F5}
\definecolor{colGridHdr}{HTML}{C6E0F5}
\definecolor{colGrid}{HTML}{EBF4FC}
\definecolor{colDerivedHdr}{HTML}{BEE6DF}
\definecolor{colDerived}{HTML}{E8F7F4}
\definecolor{colWeatherHdr}{HTML}{F7E3AC}
\definecolor{colWeather}{HTML}{FDF7E4}
\definecolor{colCommHdr}{HTML}{F5CFC0}
\definecolor{colComm}{HTML}{FCEEE8}
\definecolor{colPriceHdr}{HTML}{D5CEF2}
\definecolor{colPrice}{HTML}{F0EDFA}
\definecolor{colCalHdr}{HTML}{C4E6C3}
\definecolor{colCal}{HTML}{EBF7EB}

\begin{table}[htbp]
\centering
\caption{Feature set used for all forecasting models, grouped by domain category. For the bolded features (\#11, 12, 13), historical day-ahead weather forecasts generated on day $N-1$ for day $N$ are used as proxies to preserve the realistic information set available at the time of prediction. Specifically, wind and solar forecasts serve as proxies for expected renewable energy generation, while temperature forecasts capture expected electricity demand/grid load on day $N$. Adapted from~\cite{pandit2026}.}
\label{tab:features}
\setlength{\aboverulesep}{0pt}
\setlength{\belowrulesep}{0pt}
\resizebox{\columnwidth}{!}{
\begin{tabular}{l l l}
\toprule
No. & Variable & Explanation (Unit) \\
\midrule
\rowcolor{colTargetHdr} \multicolumn{3}{l}{\textbf{Target variable}} \\
\rowcolor{colTarget} 1  & Day\_Ahead\_Auction\_DE\_LU & Day-ahead auction price for the DE-LU bidding zone. Target variable (EUR/MWh) \\
\rowcolor{colGridHdr} \multicolumn{3}{l}{\textbf{Core grid features}} \\
\rowcolor{colGrid} 2  & Load & Actual system load, lagged 24\,h (target hour $<$ 11) or 48\,h (target hour $\ge$ 11) to respect cutoff (MW) \\
\rowcolor{colGrid} 3  & Wind\_Total & Actual combined onshore/offshore wind generation, lagged 24\,h/48\,h (MW) \\
\rowcolor{colGrid} 4  & Solar\_Clean & Actual solar generation, lagged 24\,h/48\,h, set to 0 if $\le$ 1.5\,MW (MW) \\
\rowcolor{colDerivedHdr} \multicolumn{3}{l}{\textbf{Derived interaction and ramp features}} \\
\rowcolor{colDerived} 5  & Net\_Load & Lagged Load minus lagged renewable generation (Wind\_Total + Solar\_Clean) (MW) \\
\rowcolor{colDerived} 6  & Renewable\_Ratio & Ratio of lagged renewable generation to lagged Load (--) \\
\rowcolor{colDerived} 7  & Net\_Load\_Ratio & Ratio of Net\_Load to lagged Load (--) \\
\rowcolor{colDerived} 8  & Wind\_Delta\_1h & Change in lagged wind generation vs.\ 1\,h earlier (MW) \\
\rowcolor{colDerived} 9 & Solar\_Delta\_1h & Change in lagged solar generation vs.\ 1\,h earlier (MW) \\
\rowcolor{colDerived} 10 & Load\_Delta\_3h & Change in lagged Load vs.\ 3\,h earlier (MW) \\
\rowcolor{colWeatherHdr} \multicolumn{3}{l}{\textbf{Weather proxy features}} \\
\rowcolor{colWeather} 11 & \textbf{Solar\_Forecast} & Day-ahead solar irradiance forecast for target timestamp (W/m$^2$) \\
\rowcolor{colWeather} 12 & \textbf{Tempr\_Forecast} & Day-ahead temperature forecast for target timestamp ($^\circ$C) \\
\rowcolor{colWeather} 13 & \textbf{Wind\_Cube\_Forecast} & Cube of day-ahead wind speed forecast for target timestamp (m$^3$\,s$^{-3}$) \\
\rowcolor{colCommHdr} \multicolumn{3}{l}{\textbf{Commodity features}} \\
\rowcolor{colComm} 14 & CO2\_Price & Emission allowance price available as of day-ahead standpoint (EUR/tCO$_2$) \\
\rowcolor{colComm} 15 & Gas\_Price & Gas futures price available as of day-ahead standpoint (EUR/MWh) \\
\rowcolor{colPriceHdr} \multicolumn{3}{l}{\textbf{Autoregressive price features}} \\
\rowcolor{colPrice} 16 & Price\_Lag\_Core & Auction price 24\,h before target (hour $<$ 11) or 48\,h before (hour $\ge$ 11) (EUR/MWh) \\
\rowcolor{colPrice} 17 & Price\_Lag\_48h & Auction price 48\,h before target (hour $<$ 11) or 72\,h before (hour $\ge$ 11) (EUR/MWh) \\
\rowcolor{colPrice} 18 & Price\_Lag\_1W & 7-day auction price before target as of standpoint (EUR/MWh) \\
\rowcolor{colPrice} 19 & Price\_MA\_1D & 1-day moving average of auction price as of standpoint (EUR/MWh) \\
\rowcolor{colPrice} 20 & Price\_MA\_7D & 7-day moving average of auction price as of standpoint (EUR/MWh) \\
\rowcolor{colPrice} 21 & Price\_MA\_30D & 30-day moving average of auction price as of standpoint (EUR/MWh) \\
\rowcolor{colPrice} 22 & Price\_Rolling\_Std\_24h & Standard deviation of auction price over prior 24\,h (EUR/MWh) \\
\rowcolor{colPrice} 23 & Price\_Min\_24h & Minimum auction price over previous day (EUR/MWh) \\
\rowcolor{colPrice} 24 & Price\_Max\_24h & Maximum auction price over previous day (EUR/MWh) \\
\rowcolor{colCalHdr} \multicolumn{3}{l}{\textbf{Calendar features}} \\
\rowcolor{colCal} 25 & Target\_Weekday & Day-of-week index for target timestamp (--) \\
\rowcolor{colCal} 26 & Target\_Is\_Holiday & Dummy flag for public holidays (--) \\
\rowcolor{colCal} 27 & Target\_Is\_Weekend & Dummy flag for weekends (--) \\
\rowcolor{colCal} 28 & Target\_Hour & Hour-of-day index for target timestamp (--) \\
\rowcolor{colCal} 29 & Target\_Month & Month-of-year index for target timestamp (--) \\
\rowcolor{colCal} 30 & Hour\_Sin & Sine of Target\_Hour, cyclical encoding (--) \\
\rowcolor{colCal} 31 & Hour\_Cos & Cosine of Target\_Hour, cyclical encoding (--) \\
\bottomrule
\end{tabular}
}
\end{table}
\FloatBarrier

\subsection*{Data Preprocessing}

Following the data curation procedure in~\cite{pandit2026}, hourly historical numerical weather predictions are retrieved from the Open-Meteo Historical Forecast API across eight candidate German stations: four northern coastal and offshore wind sites (Heligoland, St.~Peter-Ording, Schleswig, and Rostock), two southern solar sites (München and Stuttgart), and two major population and industrial hubs (Köln and Potsdam). Each candidate station variable $X_{j,t}$ is evaluated via its Pearson correlation $r_{\mathrm{ind},j}$ against the corresponding national target series $Y_t$ (actual total wind generation, total solar generation, or system load).

For renewable generation proxies where individual stations exceed the relevance threshold $r_{\mathrm{ind},j} > 0.7$ and the spatial arithmetic mean $\bar{X}_t = \frac{1}{M}\sum_{j=1}^{M} X_{j,t}$ outperforms every individual site ($r_{\mathrm{avg}} > \max_j r_{\mathrm{ind},j}$), an unweighted spatial average ($w_j = 1/M$) is adopted~\cite{pandit2026}:
\begin{itemize}
    \item \textbf{Cubed wind speed (\texttt{Wind\_Cube\_Forecast}):} Cubed forecast wind speeds $v_{j,t}^3$ across the $M = 4$ northern coastal and offshore stations, Heligoland ($r_{\mathrm{ind}} = 0.83$), St.~Peter-Ording ($r_{\mathrm{ind}} = 0.82$), Schleswig ($r_{\mathrm{ind}} = 0.77$), and Rostock ($r_{\mathrm{ind}} = 0.73$), are combined with equal weights ($w_j = 0.25$), increasing correlation with national wind generation to $r_{\mathrm{avg}} = 0.86$.
    \item \textbf{Solar irradiance (\texttt{Solar\_Forecast}):} Forecast global solar irradiance across the validated $M = 2$ station subset selected from the candidate pool, Potsdam ($r_{\mathrm{ind}} = 0.83$) and München ($r_{\mathrm{ind}} = 0.82$), is combined with equal weights ($w_j = 0.50$), increasing correlation with national solar generation to $r_{\mathrm{avg}} = 0.89$.
\end{itemize}

By contrast, raw station temperatures exhibit weak linear correlations with national electricity demand, specifically $r_{\mathrm{ind}} = -0.21$ for Stuttgart and Köln, $r_{\mathrm{ind}} = -0.20$ for Potsdam, and $r_{\mathrm{ind}} = -0.19$ for München, because load responds nonlinearly to ambient temperature (increasing during both winter heating and summer cooling extremes relative to a thermal comfort minimum)~\cite{pandit2026}. Since the $|r_{\mathrm{ind},j}| > 0.7$ criterion is not met, the national temperature index is constructed via a feature-importance-weighted spatial average~\cite{pandit2026}. An auxiliary XGBoost regression model is fitted to predict national system load from the four hub temperature forecasts alongside calendar encodings (hour of the day, day of the week, and month of the year), achieving a test coefficient of determination of $R^2 = 0.92$. Extracting the raw split-gain feature importances $f_j$ of the four temperature inputs and normalizing them to sum to unity,
\begin{equation}
    w_j = \frac{f_j}{\sum_{k=1}^{4} f_k}, \qquad
    \mathrm{Tempr\_Forecast}_t = \sum_{j=1}^{4} w_j T_{j,t},
\end{equation}
yields station weights of $w_{\mathrm{Stuttgart}} = 0.3993$ ($39.93\%$), $w_{\mathrm{K\ddot{o}ln}} = 0.3052$ ($30.52\%$), $w_{\mathrm{M\ddot{u}nchen}} = 0.1860$ ($18.60\%$), and $w_{\mathrm{Potsdam}} = 0.1094$ ($10.94\%$). Table~\ref{tab:weather_weights} summarizes the constituent stations, validation correlations, and final aggregation weights for all three proxies.

\begin{table}[htbp]
    \centering
    \caption{Station composition, individual and aggregated Pearson correlations ($r_{\mathrm{ind}}$, $r_{\mathrm{avg}}$) with national targets, and spatial aggregation weights $w_j$ for the three national weather proxies~\cite{pandit2026}.}
    \label{tab:weather_weights}
    \begin{tabular}{llcc}
        \toprule
        Proxy Feature & Weather Station & Individual $r_{\mathrm{ind}}$ & Weight $w_j$ \\
        \midrule
        \texttt{Wind\_Cube\_Forecast} & Heligoland & $0.83$ & $0.2500$ \\
        ($r_{\mathrm{avg}} = 0.86$) & St.~Peter-Ording & $0.82$ & $0.2500$ \\
         & Schleswig & $0.77$ & $0.2500$ \\
         & Rostock & $0.73$ & $0.2500$ \\
        \midrule
        \texttt{Solar\_Forecast} & Potsdam & $0.83$ & $0.5000$ \\
        ($r_{\mathrm{avg}} = 0.89$) & München & $0.82$ & $0.5000$ \\
        \midrule
        \texttt{Tempr\_Forecast} & Stuttgart & $-0.21$ & $0.3993$ \\
        (XGBoost load $R^2 = 0.92$) & Köln & $-0.21$ & $0.3052$ \\
         & München & $-0.19$ & $0.1860$ \\
         & Potsdam & $-0.20$ & $0.1094$ \\
        \bottomrule
    \end{tabular}
\end{table}

\subsection*{Feature Set}

To capture the physical, economic, and temporal drivers of day-ahead electricity prices without introducing look-ahead leakage, the dataset comprises the target day-ahead auction price for the DE-LU bidding zone alongside 30 input features (31 variables in total). All time series are indexed in coordinated universal time (UTC) to avoid daylight-saving shifts, and every predictor is constructed strictly from information available at the daily forecast standpoint of 11:00\,UTC on day $d-1$, prior to the 12:00\,CET day-ahead market gate closure for delivery day $d$. Notably, TSO day-ahead load and renewable generation forecasts (e.g., from ENTSO-E) are deliberately excluded: because their publication and update timestamps extend as late as 18:00 on day $d-1$, incorporating them retrospectively would violate the 11:00\,UTC information cutoff. All variables, units, and lag conventions are summarized in Table~\ref{tab:features}, where distinct background colors visually separate the target variable from the six functional feature categories: core grid, derived interaction, weather proxy, commodity, autoregressive price, and calendar features.

\begin{description}

\item[\textbf{Core grid and derived interaction features.}] Core grid features consist of realized system load (\texttt{Load}), combined onshore and offshore wind generation (\texttt{Wind\_Total}), and solar generation (\texttt{Solar\_Clean}, where values $\le 1.5\,\text{MW}$ are thresholded to zero to suppress nighttime measurement noise). To respect the 11:00\,UTC forecast standpoint, realized values for target delivery hour $h$ are lagged by 24\,h when $h < 11{:}00$\,UTC and by 48\,h when $h \ge 11{:}00$\,UTC; while this piecewise lag rule introduces a step transition at the 11:00\,UTC boundary, the multi-year training span allows the models to accommodate any resulting regime shift. Because electricity prices respond to residual demand along the merit-order curve rather than raw generation alone, six derived features supplement the core grid series: residual demand (\texttt{Net\_Load}, defined as lagged load minus lagged wind and solar generation), the \texttt{Renewable\_Ratio}, the \texttt{Net\_Load\_Ratio}, and short-term ramp terms (1\,h changes for wind and solar, and 3\,h changes for load) that capture rapid supply or demand fluctuations stressing system flexibility.

\item[\textbf{Weather proxy features.}] To compensate for the exclusion of late-timestamp TSO generation and load forecasts, three numerical weather prediction proxies for the target delivery timestamp (sourced from Open-Meteo and aggregated as detailed in the \textit{Data Preprocessing} section) represent expected renewable infeed and weather-driven demand: the unweighted multi-station solar irradiance index (\texttt{Solar\_Forecast}, $r_{\mathrm{avg}} = 0.89$), the unweighted spatial average of cubed forecast wind speeds (\texttt{Wind\_Cube\_Forecast}, $r_{\mathrm{avg}} = 0.86$), which captures the cubic physical scaling of turbine power output with wind speed, and the XGBoost-importance-weighted temperature index (\texttt{Tempr\_Forecast}, auxiliary load model $R^2 = 0.92$), which reflects regional demand concentration across major population and industrial hubs~\cite{pandit2026}. As archived weather forecasts do not expose exact intraday issuance timestamps, these variables serve as historical day-ahead weather proxies.

\item[\textbf{Commodity, autoregressive, and calendar features.}] Marginal generation costs of thermal power plants are captured by natural gas futures (\texttt{Gas\_Price}) and carbon emission allowance prices (\texttt{CO2\_Price}) available at the 11:00\,UTC forecast standpoint. To account for effects like price persistence or mean reversion, we include autoregressive price lags alongside rolling summary statistics. Price persistence reflects the short-term inertia of the power system, where slow-moving factors such as fuel costs, thermal plant availability, and multi-day weather regimes cause prices to remain correlated across consecutive days. Conversely, mean reversion captures the tendency of extreme price spikes or negative dips to decay back toward a fundamental equilibrium governed by the marginal generation costs of the merit order curve. Specifically, nine autoregressive price features encode recent day-ahead auction prices aligned with the cutoff, specifically the core lag at 24\,h or 48\,h (\texttt{Price\_Lag\_Core}), the two-day lag at 48\,h or 72\,h (\texttt{Price\_Lag\_48h}), and the one-week lag (\texttt{Price\_Lag\_1W}), alongside 1-, 7-, and 30-day moving averages, rolling 24\,h price volatility (\texttt{Price\_Rolling\_Std\_24h}), and previous-day minimum and maximum prices, all evaluated strictly up to the forecast standpoint. Finally, seven calendar features encode predictable daily, weekly, and seasonal consumption patterns via indicators for day of week, weekend, public holiday, month, and target hour, with the hour additionally transformed into cyclical sine and cosine components (\texttt{Hour\_Sin}, \texttt{Hour\_Cos}) to preserve continuity across midnight.
\end{description}

\subsection*{Dynamic Feature Optimization and Hyperparameter Tuning}

To maximize forecasting accuracy, we implement a joint forward feature selection and hyperparameter grid-search orchestrator. Rather than pruning from a full feature set, the algorithm incrementally constructs an optimal subset of predictors while simultaneously tuning the NG-RC structural hyperparameters: delay history length $k$, sub-sampling step size $s$, and ridge regularization strength $\beta$. This optimization pipeline is executed independently for both the linear and quadratic NG-RC architectures across four iterative stages:

\begin{enumerate}
    \item \textbf{Initialization:} The active feature set $\mathcal{A}$ is initialized as empty, the candidate pool $\mathcal{U}$ comprises all $30$ available input variables, and the baseline validation $\text{MAE}$ is set to infinity.
    \item \textbf{Structural Parameter Optimization:} At the start of each round (from Round~2 onward, once $\mathcal{A} \neq \emptyset$), a parallelized grid search is executed over the predefined hyperparameter space $\{k\} \times \{s\} \times \{\beta\}$ using only the active subset $\mathcal{A}$. This identifies the optimal configuration $(k^*, s^*, \beta^*)$ tailored to the current feature set and updates the baseline validation $\text{MAE}$.
    \item \textbf{Candidate Feature Evaluation:} Conditioning on $(k^*, s^*, \beta^*)$, each remaining candidate feature $f \in \mathcal{U}$ is tentatively appended to $\mathcal{A}$. The model is retrained and evaluated on the validation set to quantify the marginal reduction in validation $\text{MAE}$.
    \item \textbf{Selection and Stopping Criterion:} The candidate feature $f^*$ yielding the lowest validation $\text{MAE}$ is permanently promoted to $\mathcal{A}$ and removed from $\mathcal{U}$, advancing the procedure to the next round. If no candidate improves upon the current baseline $\text{MAE}$, the search terminates to prevent overfitting and preserve model parsimony.
\end{enumerate}

As linear and nonlinear feature constructions exhibit fundamentally different dimensional scaling and memory characteristics, we define separate hyperparameter search grids for each formulation to prevent a combinatorial explosion in model complexity:

\begin{itemize}
    \item \textbf{NG-RC Linear:} $k \in [1, 2, 4, 8, 16, 32]$, $s \in [1, 2, 3]$, $\beta \in [0.01, 0.1, 1, 10, 100, 1000]$, and polynomial orders $O = [1]$.
    \item \textbf{NG-RC Quadratic:} $k \in [1, 2, \dots, 10]$, $s \in [1, 2]$, $\beta \in [10, 100, 1000]$, and polynomial orders $O = [1, 2]$.
\end{itemize}

For the quadratic architecture, the delay horizon $k$ is restricted to shorter windows and stronger regularization ($\beta \ge 10$) is enforced to control the combinatorial growth of second-order cross-terms. In addition to the individual architectures, we evaluate an \textbf{NG-RC ensemble} model formed as an equally weighted ensemble average ($\hat{y}_{\text{ens}} = 0.5\,\hat{y}_{\text{lin}} + 0.5\,\hat{y}_{\text{quad}}$) of the independently optimized linear and quadratic predictions.

The joint optimization procedure converged on two distinct feature subsets and temporal regimes (Table~\ref{tab:ngrc_parameters}). Notably, the linear model looks further back into historical trajectories ($k = 32$, $s = 1$, $\beta = 10$) and retains $16$ variables spanning demand fundamentals, renewable generation ratios, intra-day gradients, commodity prices, calendar embeddings, and explicit lagged price anchors (\texttt{Price\_Lag\_48h}, \texttt{Price\_Min\_24h}). Conversely, the quadratic model operates over a compact short-term window ($k = 7$, $s = 1$, $\beta = 100$) with $10$ selected variables, relying on second-order interactions between smoothed or forecasted fundamentals (\texttt{Solar\_Clean}, \texttt{Solar\_Forecast}, \texttt{Price\_MA\_7D}, \texttt{Load\_Delta\_3h}) and key calendar and commodity drivers.

\begin{table}[htbp]
  \centering
  \caption{Converged hyperparameters and selected feature subsets for NG-RC linear and quadratic architectures.}
  \label{tab:ngrc_parameters}
  \begin{tabular}{l l l}
    \toprule
    \textbf{Parameter} & \textbf{NG-RC Linear} & \textbf{NG-RC Quadratic} \\
    \midrule
    Number of time delays $k$ & $32$ & $7$ \\
    Shift step $s$ & $1$ & $1$ \\
    Polynomial orders $O$ & $[1]$ & $[1, 2]$ \\
    Regularization $\beta$ & $10$ & $100$ \\
    Selected feature count $N_x$ & $16$ & $10$ \\
    \midrule
    Selected features & \texttt{Gas\_Price}, \texttt{Target\_Is\_Weekend}, & \texttt{Gas\_Price}, \texttt{Target\_Weekday}, \\
     & \texttt{Wind\_Cube\_Forecast}, \texttt{Target\_Hour}, & \texttt{Target\_Hour}, \texttt{Wind\_Cube\_Forecast}, \\
     & \texttt{Renewable\_Ratio}, \texttt{Target\_Weekday}, & \texttt{Load\_Delta\_3h}, \texttt{Solar\_Forecast}, \\
     & \texttt{Wind\_Delta\_1h}, \texttt{Solar\_Delta\_1h}, & \texttt{Hour\_Cos}, \texttt{Solar\_Clean}, \\
     & \texttt{Price\_Lag\_48h}, \texttt{Net\_Load}, & \texttt{Price\_MA\_7D}, \texttt{Target\_Is\_Weekend} \\
     & \texttt{CO2\_Price}, \texttt{Target\_Is\_Holiday}, & \\
     & \texttt{Load}, \texttt{Price\_Min\_24h}, & \\
     & \texttt{Hour\_Sin}, \texttt{Hour\_Cos} & \\
    \bottomrule
  \end{tabular}
\end{table}

For the benchmark models, feature selection is embedded directly within the respective estimators. Furthermore, whereas both LEAR and XGBoost are trained as $24$ separate hour-of-day sub-models, all NG-RC architectures are trained as a unified model jointly predicting the full $24\,\text{h}$ horizon. For LEAR, regularization tuning is performed implicitly during estimation over the combined training and validation window of $720$~days. XGBoost is evaluated using its default hyperparameter configuration (Table~\ref{tab:xgb_params_basic}), as preliminary tuning yielded no performance gains over the baseline.

\begin{table}[htbp]
  \centering
  \caption{XGBoost base hyperparameter configuration.}
  \label{tab:xgb_params_basic}
  \begin{tabular}{ll}
    \toprule
    \textbf{Hyperparameter} & \textbf{Value} \\
    \midrule
    Learning Rate \texttt{learning\_rate} & 0.1 \\
    Number of Trees \texttt{n\_estimators} & 100 \\
    Maximum Depth \texttt{max\_depth} & 3 \\
    Objective Function \texttt{objective} & \texttt{reg:squarederror} \\
    Parallel Threads \texttt{n\_jobs} & -1 (All cores) \\
    Random Seed \texttt{random\_state} & 42 \\
    \bottomrule
  \end{tabular}
\end{table}

\subsection*{Software Implementation}
All forecasting pipelines, statistical evaluations, and visualization routines were implemented in Python. During software development, generative AI (Gemini, Google) was used to assist with code refactoring, boilerplate scripting, and plotting routines. All AI-assisted code was reviewed and tested by the authors, who take full responsibility for the integrity and accuracy of the software.

\section*{Author Contributions}
\textbf{Roman Lind:} Methodology, Software, Validation, Formal analysis, Investigation, Writing - Original Draft, Visualization. \textbf{Karoline Brucke:} Formal analysis, Data Curation, Writing - Original Draft, Writing - Review \& Editing. \textbf{Davide Prosperino:} Formal analysis, Writing - Review \& Editing. \textbf{Sagar Pandit:} Formal analysis, Data Curation. \textbf{Christoph Räth:} Conceptualization, Supervision, Project administration.

\section*{Data Availability}
All datasets used in this study are publicly available. Day-ahead electricity spot prices, system load, wind and solar generation, natural gas futures, and carbon emission allowance prices were obtained from the Bundesnetzagentur SMARD platform via Fraunhofer Energy-Charts (\url{https://www.energy-charts.info}). Historical day-ahead weather forecasts were retrieved from the Open-Meteo Historical Forecast API (\url{https://open-meteo.com}). 2025 model forecasts are available from the corresponding author upon reasonable request. As the data are publicly available, we refer the reader to the subsections Data Set, Data Sources and Data Preprocessing of section Methods for further details.

\section*{Code Availability}
The Python code implementing the NG-RC forecasting pipeline, feature optimization, and baseline evaluations is available from the corresponding author upon reasonable request.

\section*{Acknowledgments}
We wish to acknowledge Daniel Köglmayr for helpful discussions. During the preparation of this manuscript, the authors used Gemini (Google) to improve readability and phrasing; all text was subsequently reviewed and edited by the authors, who take full responsibility for the published content. The authors received no specific funding for this work.

\section*{Competing Interests}
C.\ R. has financial interests as co-founder of Entrox Systems, which is commercializing RC. The remaining authors declare no competing interests.

\bibliography{NGRC4energy_exchange}

\end{document}